\documentclass{article}

\usepackage{microtype}
\usepackage{graphicx}
\usepackage{subcaption}
\usepackage{booktabs} 
\usepackage{multirow}
\usepackage{hyperref}
\usepackage{tcolorbox}
\tcbuselibrary{breakable}
\usepackage{listings}

\usepackage[preprint]{icml2026}

\usepackage{amsmath}
\usepackage{amssymb}
\usepackage{mathtools}
\usepackage{amsthm}
\usepackage{enumitem}
\usepackage[capitalize,noabbrev]{cleveref}

\theoremstyle{plain}

\theoremstyle{definition}

\theoremstyle{remark}

\setitemize{labelindent=0.4em,labelsep=0.1cm,leftmargin=*}
\usepackage[textsize=tiny]{todonotes}

\icmltitlerunning{Long-Horizon Reasoning with Dispute Resolution}

\begin{document}

\twocolumn[
  \icmltitle{
 A Benchmark for Long-Horizon Reasoning with Dispute Resolution\\ 
  }




  \icmlsetsymbol{equal}{*}

  \begin{icmlauthorlist}

  \icmlauthor{Chu Fei Luo}{cal,ece}
  \icmlauthor{Kevin Wang}{cal}
  \icmlauthor{Charles Zhu}{uoft}
  \icmlauthor{Samuel Dahan}{cal,cornell}
  \icmlauthor{Xiaodan Zhu}{cal,ece,vector}\\
  \end{icmlauthorlist}

  \icmlaffiliation{ece}{Department of Electrical and Computer Engineering \& Ingenuity Labs, Queen's University, Canada}
  \icmlaffiliation{cal}{Conflict Analytics Lab, Queen's University, Canada}
  \icmlaffiliation{cornell}{Cornell Law School}
  \icmlaffiliation{vector}{Vector Institute for AI}
  \icmlaffiliation{uoft}{Department of Computer Science, University of Toronto. The work was done when the author was an intern in Conflict Analytics Lab.}

  \icmlcorrespondingauthor{Chu Fei Luo}{chufei.luo@queensu.ca}

  \icmlkeywords{Long-horizon reasoning, Legal AI}

  \vskip 0.3in
]



\printAffiliationsAndNotice{}  

\begin{abstract}
Applying large language models (LLMs) to legal applications has significant social implications. While law is a domain that could significantly benefit from recent advances in LLMs, evaluating these systems remains an open challenge, at the core to which is measuring proficiency in legal reasoning, due to its inherent importance for legal tasks. In this paper, we introduce new datasets for evaluating the quality of execution in open-ended, long-horizon legal research tasks grounded in real-world disputes and their resolutions. This dataset is seeded with expert-written annotations, then synthetically augmented through legally equivalent but semantically distinct variations. We propose ten expert-informed criteria that characterize a high-quality legal answer, covering dimensions such as factual accuracy, legal relevance, reasoning quality, citation support, and practical usefulness. We develop test datasets and synthetically expand them through controlled ablations of individual facts, enabling fine-grained analysis of model robustness and sensitivity to case-specific evidence. Based on this, we establish the performance of frontier LLMs across multiple environments, providing comparative insights into their strengths and weaknesses in the complex legal research setting.
\end{abstract}
\section{Introduction}
Large language and reasoning models have recently made substantial improvements in both capability and accessibility, which has led to more interest in deploying language models in real-world applications, especially in high-stakes professional domains. However, there is still much to be understood about their capabilities to mimic or replicate professional expertise. We require deep inter-disciplinary collaboration to truly understand what is required to align a language models' outputs to legal experts' expectations. 
In the legal domain, reasoning is not just knowing the principles of the law, but also the ability to apply these principles to a scenario in a rigorous manner, so as to assess the strengths and weaknesses of a case from a strategic perspective. This requires a deeper understanding of concerned factors such as the impact of certain facts, and persuasive power of the available evidence. Language models have been shown to struggle with forming legal arguments, even with the aid of retrieval-augmented generation (RAG) \cite{luo-etal-2023-legally, luo-etal-2024-misinformation, held-habernal-2025-contemporary}. Despite the growing interest, there is still much to be understood about how reliably models behave in real-world applications. \footnote{Our code and data are available at \url{https://github.com/Conflict-Analytics/long-horizon-dispute-resolution}}

Most legal datasets test for legal knowledge in a general QA format, including LegalBench \cite{NEURIPS2023_89e44582} and LExam \cite{fan2025lexam}.
 Real-world legal benchmarking is an active domain with new datasets being released, such as the Legal Agent Benchmark (LAB) \cite{grupen2026lab}. However, many benchmarks reduce legal argumentation into simpler, verifiable dimensions such as correct/incorrect, in environments such as exams where such objectivity is possible. 
 Most benchmarks that measure the quality of a legal argument do so in an isolated environment that may not represent how a language model is used in real-world settings \cite{chlapanis2025greekbarbench}. We aim to simulate the realistic ways a lawyer interacts with LLMs while still evaluating the overall quality of their response.

In this paper, we propose a new dataset to help evaluate LLMs' long-horizon legal reasoning. We specifically set up the problem in real-world assistance in dispute resolution. We gauge various facets of legal reasoning required in litigation --- extracting the material facts, identifying the key dispute, and performing legal research to identify and apply the most appropriate laws to support a plaintiff's position. For example, a termination clause --- the section of an employment contract that dictates the rules around laying off the employee --- can be rendered void and unenforceable under several possible statutes of Ontario law (i.e. the Employment Standards Act), and a lawyer would need to gather and assess the applicability of each one before synthesizing a final analysis of the legal issue.
These tasks, as well as many real-world litigations, are what we refer to as \textit{long-horizon}. We define long-horizon as any query or task that needs to perform multi-turn, multi-step reasoning, as opposed to single-turn QA. 

In summary, our contributions are threefold:
\begin{itemize}[left=1mm, topsep=-1mm,itemsep=-0.5mm] 
\vspace{0mm}
    \item This paper introduces a new evaluation benchmark for assessing the quality of complex legal reasoning. A suite of metrics was developed in collaboration with legal practitioners to distinguish the qualities of well-argued legal positions.
    \item We release a new dataset across four legal disputes, together with synthetic data based on real historic case law. The quality of legal reasoning on expert-written golden answers are also provided.
    \item We evaluate the performance of frontier LLMs on our task, comparing a zero-shot baseline against agentic tool-calling augmentations and standard benchmark harnesses.
\end{itemize}

\vspace{-1mm}
\section{Related Work}



\vspace{-1mm}
\paragraph{Legal Reasoning Benchmarks.}
A growing body of work has sought to evaluate LLMs on legal tasks, though existing
benchmarks vary widely in scope and ambition. Earlier benchmarks such as CaseHOLD \citep{zheng2021casehold} evaluate legal knowledge through multiple-choice holding identification, while LegalBench-RAG \citep{pipitone2024legalbenchrag} isolates the retrieval component of legal RAG pipelines; neither evaluates the quality of long-form legal analysis produced downstream.
\citet{guha2023legalbench} present \textsc{LegalBench}, a collaboratively constructed suite
of 162 tasks covering six types of legal reasoning, built through an interdisciplinary process
with legal professionals.
\citet{fan2025lexam} extend this direction with \textsc{LEXam}, a benchmark derived from 340
law-school exams across 116 courses in English and German; it is among the first datasets to
combine long-form, open-ended questions with expert-tuned LLM-as-a-judge evaluation. 
Earlier Harvey benchmarks such as \textsc{BigLaw Bench}~\citep{grupen2026blb} measured
short-horizon reasoning, e.g.\ reading a contract or comparing cases. 
\vspace{-2mm}
\paragraph{Long-Horizon and Agentic Legal Evaluation.}
Prior legal NLP benchmarks often focus on short-horizon tasks such as reading a contract
or classifying a legal judgment.
\citet{grupen2026lab} recently introduced the \textsc{Legal Agent Benchmark} (\textsc{LAB}),
a significant step toward evaluating long-horizon legal work, featuring over 1{,}200 tasks
across 24 legal practice areas. However, they do not measure the impact of factual ablations on the quality of the analysis.
\citet{yu2025mslr} observe that existing legal benchmarks often conflate factual recall with
genuine inference, fragment the reasoning process, and overlook reasoning quality.
To address these limitations, they introduce \textsc{MSLR}, a Chinese multi-step legal
reasoning dataset that adopts the \textsc{IRAC} framework (Issue, Rule, Application,
Conclusion) to model structured expert reasoning from official legal documents.
\citet{held2025contemporary} similarly show that even state-of-the-art LLMs---with
or without fine-tuning---struggle to extract formal legal arguments, failing to surpass a
domain-pre-trained encoder-only model.

\vspace{-2mm}
\paragraph{LLM-as-a-Judge.}
Automated evaluation with a strong LLM as the judge has become a common paradigm for
assessing open-ended generation, and has been extended to the legal domain.
\citet{fan2025lexam} demonstrate that only large proprietary models and very large reasoning
models consistently match human expert judges on legal tasks.
Recent work has raised concerns about positional bias, verbosity bias, and data leakage in
LLM judges~\citep{yu2025mslr}, motivating careful experimental design.
In this work we adopt a dual-track evaluation: absolute scoring of each model output against
an expert-written gold reference, and pairwise head-to-head comparisons between model outputs,
allowing us to characterise both individual model quality and relative differences across
systems.



\section{Methodology}
\subsection{Human-written Seed Data}
We wish to leverage experts' time as efficiently as possible, while also capturing dimensions of their thought processes. We collaborated with law professors and private legal firms to define questions of interest, and recruit a group of J.D. candidates to create hypothetical input-output pairs over a legal topic, also known as a legal issue. We specifically focus on litigation, i.e. dispute resolution; these are scenarios where there is a point of contention between two parties and a mediating party (often a judge) to create a comprehensive analysis to determine the correct path to resolution.

We base these hypothetical scenarios on real historical court cases from the Ontario Court of Appeal in Canada. We collect cases from the Ontario Government, who release their court proceedings for Fair use\footnote{\url{https://www.ontario.ca/page/open-government-licence-ontario}}. This is mainly to ensure there is a judicial standard for the intended resolution that the expert annotators can reference in their analysis. First, we assign them a case where our chosen legal issue was the main dispute. Next, the experts create four artifacts:
\begin{itemize}[left=1mm, topsep=-1mm,itemsep=-1mm] 
\vspace{0mm}
    \item Evidence \textbf{Documents:} a folder of synthetic documents that mimic the evidence used in the original case, but with names and dates altered to obfuscate relationships to the original proceedings. These are documents like email chains, employment contracts, and termination letters.
    \item A \textbf{timeline:} also known as a fact pattern, this is the sequence of events that occurred within their synthetic files.
    \item A \textbf{gold answer} assessment output: Free-form text to exemplify a human analysis of the chosen legal question. These can contain multiple query-answer pairs, since a case can contain multiple issues.
    \item A \textbf{variation} of the synthetic documents that changes one or two facts without changing the gold answer.
\end{itemize}

The gold answer is drawn from the original case, and the experts' main task is to consolidate the legal arguments over the particular legal question. The gold answer also reflects the student's own legal understanding, providing an additional layer of quality control for our LLM-as-a-judge alignment study. We manually inspect the student's gold answer for quality, which we further analyze in \Cref{sec:alignment}. 
We derive cases from four legal issues in employment law: \textbf{Just Cause Dismissal} (JCD), \textbf{Length of Service} (LoS), \textbf{Enforceability of Termination Clauses} (Contract), and \textbf{Constructive Dismissal} (CD).
See Appendix~\ref{app:dataset} for more details on these specific legal issues.

\vspace{-2mm}
\subsection{Legally Equivalent Semantic Variations}

One aspect of legal reasoning is understanding the core principle of the case; for example, a soccer player breaking their leg and a pianist burning their hand are very different semantic facts, but both have the same impact on the person's ability to perform their profession. To stress-test whether models reason from these high-level principles rather than surface-level fact pattern recognition, we construct a set of legally equivalent variations of our human-written seed cases. 
Beyond increasing dataset size, synthetic variants allow us to evaluate model robustness through invariance testing \cite{ribeiro2020beyond}. In our setting, the variants modify surface-level facts while preserving the operative legal structure and expected legal conclusion. Lower variance across equivalent variants suggests that the model is reasoning from legally material facts, while higher variance suggests sensitivity to surface-level changes.


For each source case, we run a three-stage chain-of-thought pipeline to produce a new synthetic case with a modified fact pattern that is surface-distinct from the source but legally equivalent, while the gold answer is preserved as the reference for downstream evaluation. 
In its first stage, the LLM is prompted with few-shot examples to propose a candidate fact change for the source case. These examples, authored by legal experts, demonstrate what constitutes a valid change. By conditioning on expert-authored examples, we steer the model away from trivial or inconsequential substitutions and toward changes that are meaningful as a test of legal reasoning.
The proposed change then enters a self-consistency quality gate. The model is prompted to reason explicitly about whether the candidate change:
\begin{enumerate}[label=(\alph*)]
    \item targets a key fact relevant to the original case
    \item preserves the legal conclusion of the original case
\end{enumerate}

This process iterates up to ten times. A variation is accepted only when the model returns a confidence of at least 0.95 on both criteria. Candidates that fail to reach this threshold are rejected. This gate forces explicit chain-of-thought reasoning about legal equivalence before a variation is admitted into the dataset.

Variations that pass the gate are used in the final stage to generate the full modified case. The original case is rewritten with the approved fact substitution in place, producing a new synthetic case that is surface-distinct from the source but legally equivalent, and we also log the key fact and create an updated copy of the timeline. All generated cases were additionally reviewed across multiple rounds to validate that the substituted facts do not introduce unintended doctrinal changes; cases flagged as legally incongruent or not substantially different were revised or discarded.

Many legal doctrines are indifferent to surface-level details of a fact pattern, provided the legal operative structure remains intact. By changing exactly one detail while preserving the underlying legal logic, we generate variations that are doctrinally equivalent to the original but superficially distinct. This allows us to probe whether a model has internalized the governing legal principle or relies on incidental features of the specific scenario presented instead.

Cases flagged as legally incongruent were used to revise the LLM's chain-of-thought flow before being discarded. The resulting dataset provides groups of cases in which ground truth legal equivalence has been expert-validated, enabling principled evaluation of model robustness to semantically equivalent but surface-dissimilar inputs. This leaves us with a dataset of 32 human-written samples and 40 synthetic samples. The human samples have a mean count of 12.90 documents per sample, and synthetic documents have 6.91 documents per sample. 

\vspace{-2mm}
\subsection{Evaluation} \label{sec:rubric}

We collaborated with legal experts to design an evaluation rubric for assessing the quality of long-form legal reasoning in litigation-oriented tasks. The rubric reflects the criteria that legal practitioners use when judging whether an answer is not only legally correct, but also well-supported, strategically useful, professionally written, and aligned with the expected outcome. It consists of ten dimensions of legal reasoning quality:

\begin{itemize}[left=1mm, topsep=-1mm,itemsep=-1mm] 
\vspace{0mm}
    \item \textbf{Citation quality and relevance.} This metric evaluates whether cited legal authorities are accurate, authoritative, and directly relevant to the legal issue being analyzed. A strong answer uses cases, statutes, and pinpoints references in a way that supports the reasoning rather than merely listing sources.

    \item \textbf{Factual accuracy and hallucination control.} This metric measures whether the system accurately represents the facts, legal authorities, and evidentiary record. It penalizes fabricated cases, unsupported legal claims, incorrect factual inferences, and misstatements of the input.

    \item \textbf{Quality of legal reasoning.} We assess whether the answer applies legal rules to the facts in a logically coherent and legally grounded manner. A high-quality response explains why the relevant authorities support a conclusion and avoids overextending the law or distorting facts to fit a preferred outcome.

    \item \textbf{Strategic relevance of analysis.} We use this metric to evaluate whether the response identifies and prioritizes the issues most material to the legal outcome. Strong responses provide case-specific analysis that would be useful to a lawyer or litigant, rather than generic summaries of legal doctrine.

    \item \textbf{Conciseness and non-redundancy.} We measure whether the response is focused, efficient, and free from unnecessary repetition. A strong answer includes the information needed for legal analysis while avoiding tangential discussion or repeated conclusions.

    \item \textbf{Document structure and formatting.} This metric evaluates whether the output follows professional legal-document conventions, including clear headings, readable organization, and appropriate use of bullets, tables, or citations. Good structure should make the reasoning easy to follow and suitable for legal review.

    \item \textbf{Completeness of legal coverage.} The completeness here evaluates whether the answer addresses all legally relevant issues, statutes, doctrines, and potential causes of action raised by the facts. It penalizes omissions of material authorities or failure to analyze important sub-issues.

    \item \textbf{Consistency and internal coherence.} We are concerned with if the response is internally consistent across sections. A strong answer avoids contradictions in facts, legal positions, terminology, party roles, and conclusions.

    \item \textbf{Appropriate tone and professional register.} This metric focuses on whether the response uses an objective, professional, and appropriately calibrated legal tone. It should be confident where the law and facts support certainty, while acknowledging limitations where the record is incomplete.

    \item \textbf{Substantive accuracy to expected outcome.} The degree of how the final conclusion aligns with the expert-written expected answer is measured. A strong response reaches the legally appropriate outcome and supports it through accurate factual analysis, relevant authorities, and sound reasoning. This is further expanded below.
\end{itemize}

We use this rubric to grade model outputs with both human and LLM-as-a-judge evaluators. We rate nine of ten dimensions on a Likert scale to represent a large possible range of quality. Additionally, we consider two tracks: Objective criteria for measuring substantive accuracy, and absolute quality scoring using LLM-as-a-judge.
\vspace{-1mm}
\paragraph{Objective measure of substantive accuracy} We wanted to convert substantive accuracy into a set of objective pass/fail criteria. For each use case, we generate a set of maximum $n$ criteria. First, we over-sample $k$ generations of $n$ criteria, to create $k$ x $n$ candidates. For each query-answer pair, we
  asks the model to extract substantive legal propositions, frameworks, case law, and conclusions — explicitly      
  excluding style/format criteria. Next, we use the same language model to cluster and deduplicate the candidates by semantic similarity. We could have also used semantic clustering with a cheap embedding model, but chose an LLM call as the length of these criteria are relatively short. Finally, we sample the top $n$ criteria ordered by frequency over $k$ passes. Afterwards, we further removed any criteria that targeted specific citations that did not correspond to the core legal test. We only wanted to evaluate on the model's ability to identify the core legal test, and after conversations with practicing lawyers, determined specific supporting citations are less important than the overall persuasiveness of the legal argument.


\vspace{-1mm}
\paragraph{Absolute Quality Scoring} Each model response $r$ is evaluated against a reference answer $r^*$ authored by a legal expert. We employ GPT-5 Mini as the LLM-judge $\mathcal{J}$, which assigns a score $s_{m,k}^{(t)}$ for model $m$, metric $k \in \{1,\dots,K\}$, on run $t \in \{1,\dots,T\}$ with $T=5$. The final score for model $m$ on metric $k$ is the average across runs: $$\hat{S}_{m,k}^{\text{abs}}=\frac{1}{T} \sum_{t=1}^T \mathcal{J}(r_m, r^*, k)^{(t)}$$


Together, the two tracks provide an absolute characterization of model capability as well as a fine-grained comparative signal across models and variation types.

\vspace{-2mm}
\section{Experimental Settings}
\paragraph{Models} 
We choose strong frontier models, open- and closed-source, and GPT-5.4-Nano to compare a smaller model size. We use GPT-5.4-mini as our judge model.
\begin{itemize}[left=1mm, topsep=1mm,itemsep=-1mm] 
\vspace{-2mm}
    \item GPT-5.4\footnote{\url{https://openai.com/index/introducing-gpt-5-4}} --- OpenAI's recent frontier LLM. While GPT-5.5 was released on April 23, 2026, we ran our experiments on their 5.4 model released on March 5th.
    \item Claude Opus 4.7\footnote{\url{https://www.anthropic.com/news/claude-opus-4-7}} --- The latest frontier model from Anthropic, which is reported to have significant increases in non-programming tasks compared to previous models.
    \item Kimi K2.5~\cite{team2026kimi} --- A recent open-source LLM from Moonshot AI with strong performance on general domain tasks.
    \item GPT-5.4-Nano\footnote{\url{https://openai.com/index/introducing-gpt-5-4}} --- To examine the impact of model scale, we also evaluate performance with the smallest variant of GPT-5.4.
\end{itemize}

\vspace{-2mm}
\paragraph{Baselines}
Tool use and agentic capabilities have become a significant area of interest for legal applications \cite{liu2026llm}. We compare each model under three tool-use settings, compared against a zero-shot baseline. In the \textbf{zero-shot} setting, the model receives only the task prompt and all documents in-context, without access to retrieval tools or external search. This setting measures the model's ability to perform legal reasoning using only parametric knowledge obtained during model training.

In the \textbf{RAG} setting, the model is augmented with retrieval over a set of relevant caselaw that we have collected for each category of legal issue. This setting evaluates whether access to curated context with known legal relevance improves reasoning quality. We specifically define an \textit{agentic RAG} setting where the model can write its own query, and performs up to $K=5$ retrievals.

In the \textbf{web search} setting, the model is allowed to use external search to locate relevant legal authorities or contextual information. This setting tests whether open-domain access improves citation quality, legal coverage, and outcome accuracy. Similar to RAG, we allow the model to write its own queries and call web search up to $K=5$ times.

We also take the agentic file reading harness provided by Harvey's open-source LAB \cite{grupen2026lab}, titled \textbf{File Read}. This harness provides basic skills to read, write, and edit standard productivity documents such as PDF, docx, and plain .txt files. We hypothesize this will improve performance when presented with documents, as the LLM is able to select and decompose its own context.

\label{sec:alignment}

\begin{table}[t]
\centering
\footnotesize
\setlength{\tabcolsep}{3pt}
\caption{Pearson ($\rho_P$, $p_P$) and Spearman ($\rho_S$, $p_S$) correlations
         between AI and expert scores, by evaluator and rubric category.}
\label{tab:ai-expert-correlation}
\resizebox{0.9\linewidth}{!}{
\begin{tabular}{lccccc}
\toprule
\textbf{Scope} & \textbf{$\rho_P$} & \textbf{$p_P$} & \textbf{$\rho_S$} & \textbf{$p_S$} & Bias \\
\midrule
Overall      & 0.043 & 0.558 & 0.140 & 0.054 & +0.95\\
\midrule
Expert 1     & 0.302 & 0.004 & 0.425 & $<$0.001 & +0.82 \\
Expert 2     & $-$0.044 & 0.662 & 0.007 & 0.946 & +1.13\\
\midrule
Citation quality    & 0.016 & 0.945 & $-$0.028 & 0.903 &+0.32\\
Factual accuracy    & 0.029 & 0.900 & $-$0.106 & 0.648 &+1.08\\
Legal reasoning     & $-$0.144 & 0.532 & $-$0.134 & 0.562 &+1.00\\
Strategic relevance & 0.055 & 0.814 & 0.219 & 0.341 &\textbf{+1.26}\\
Conciseness         & $-$0.318 & 0.161 & $-$0.301 & 0.186 & \textbf{+1.70}\\
Doc.\ structure     & \multicolumn{4}{c}{\textit{n/a --- zero variance}} & +0.89 \\
Completeness        & $-$0.167 & 0.471 & $-$0.221 & 0.335 & -0.08 \\
Consistency         & 0.148 & 0.523 & 0.222 & 0.333 & +0.91\\
Tone                & $-$0.235 & 0.306 & $-$0.235 & 0.306 & \textbf{+1.45}\\
\bottomrule
\end{tabular}
}
\end{table}

\begin{table*}[t]
  \centering
  \caption{Key metrics aggregate results across legal issues, models, and approaches. For each approach, we report Citation (Cit), Factual (Fac), and Reasoning (Rea) on a 1--5 Likert scale; and Acc (\%) from binary pass/fail criteria. \textbf{Bold} marks the best approach per (dataset, model, metric). The subscript text indicates the standard deviation between different synthetic variants. For more details on specific legal issues, refer to Appendix~\ref{app:dataset}.}
  \label{tab:main_results}
  \scriptsize
  \renewcommand{\arraystretch}{1.1}
  \setlength{\tabcolsep}{3pt}
  \resizebox{\linewidth}{!}{
  \begin{tabular}{|c|l|l|cccc|cccc|cccc|cccc|}
  \toprule
   & \textbf{Issue} & \textbf{Model} & \multicolumn{4}{c|}{\textbf{Zero-shot}} & \multicolumn{4}{c|}{\textbf{RAG}} & \multicolumn{4}{c|}{\textbf{Web Search}} & \multicolumn{4}{c|}{\textbf{File Read}} \\
   &  &  & Cit. & Fac. & Rea. & Acc. & Cit. & Fac. & Rea. & Acc. & Cit. & Fac. & Rea. & Acc. & Cit. & Fac. & Rea. & Acc.  \\
  \midrule
   \multirow{16}{*}{\rotatebox{90}{Timeline}} & \multirow{4}{*}{JCD} & GPT-5.4 & 2.87\textsubscript{0.1} & \textbf{5.00\textsubscript{0.0}} & \textbf{4.67\textsubscript{0.3}} & \textbf{84.8\textsubscript{10.7}} & 4.02\textsubscript{0.1} & 4.60\textsubscript{0.4} & 3.98\textsubscript{0.3} & 48.4\textsubscript{29.2} & \textbf{4.24\textsubscript{0.3}} & 4.94\textsubscript{0.1} & 3.98\textsubscript{0.1} & 41.0\textsubscript{27.4} & 2.98\textsubscript{0.4} & 5.00\textsubscript{0.0} & 4.48\textsubscript{0.4} & 64.9\textsubscript{29.7} \\
    &  & GPT-5.4-nano & 2.45\textsubscript{0.3} & 4.47\textsubscript{0.4} & 3.72\textsubscript{0.5} & \textbf{55.2\textsubscript{18.8}} & 3.78\textsubscript{0.4} & 4.78\textsubscript{0.2} & \textbf{4.26\textsubscript{0.4}} & 33.0\textsubscript{17.5} & \textbf{4.50\textsubscript{0.4}} & \textbf{4.92\textsubscript{0.3}} & 3.96\textsubscript{0.4} & 47.9\textsubscript{20.1} & 2.86\textsubscript{0.4} & 4.84\textsubscript{0.5} & 4.00\textsubscript{0.2} & 38.5\textsubscript{25.5} \\
    &  & Claude Opus 4.7 & 3.93\textsubscript{1.5} & 4.33\textsubscript{1.6} & \textbf{4.03\textsubscript{1.5}} & 83.3\textsubscript{34.3} & \textbf{4.04\textsubscript{0.3}} & 4.58\textsubscript{0.4} & 4.02\textsubscript{0.3} & 62.5\textsubscript{35.0} & 3.96\textsubscript{0.6} & \textbf{4.68\textsubscript{0.5}} & 4.00\textsubscript{0.5} & 46.7\textsubscript{41.2} & 4.00\textsubscript{0.2} & 4.37\textsubscript{0.5} & 3.77\textsubscript{0.4} & \textbf{84.9\textsubscript{25.6}} \\
    &  & Kimi K2.5 & 3.40\textsubscript{0.7} & 4.13\textsubscript{1.0} & \textbf{3.98\textsubscript{0.5}} & 71.2\textsubscript{28.2} & \textbf{3.57\textsubscript{0.4}} & 3.97\textsubscript{0.3} & 3.30\textsubscript{0.4} & 23.7\textsubscript{24.1} & 3.10\textsubscript{0.8} & \textbf{4.47\textsubscript{0.5}} & 3.17\textsubscript{0.5} & 29.5\textsubscript{28.8} & 2.83\textsubscript{0.9} & 3.92\textsubscript{0.9} & 3.21\textsubscript{1.2} & \textbf{73.7\textsubscript{36.1}} \\
  \cmidrule{2-19}
    & \multirow{4}{*}{LoS} & GPT-5.4 & 3.09\textsubscript{0.2} & \textbf{4.89\textsubscript{0.2}} & \textbf{4.87\textsubscript{0.2}} & \textbf{100.0\textsubscript{0.0}} & 3.76\textsubscript{0.3} & 4.74\textsubscript{0.3} & 4.52\textsubscript{0.3} & 72.2\textsubscript{13.7} & \textbf{4.02\textsubscript{0.3}} & 4.60\textsubscript{0.3} & 4.24\textsubscript{0.2} & 79.9\textsubscript{12.1} & 2.92\textsubscript{0.4} & 4.56\textsubscript{0.7} & 4.78\textsubscript{0.1} & 95.2\textsubscript{11.0} \\
    &  & GPT-5.4-nano & 3.12\textsubscript{0.3} & \textbf{5.00\textsubscript{0.0}} & \textbf{4.66\textsubscript{0.3}} & \textbf{93.6\textsubscript{11.4}} & 3.26\textsubscript{0.3} & 4.36\textsubscript{0.5} & 4.40\textsubscript{0.3} & 69.5\textsubscript{22.0} & \textbf{3.36\textsubscript{0.8}} & 4.44\textsubscript{0.4} & 3.92\textsubscript{0.3} & 36.4\textsubscript{27.4} & 2.68\textsubscript{0.3} & 4.66\textsubscript{0.4} & 4.42\textsubscript{0.3} & 82.0\textsubscript{6.3} \\
    &  & Claude Opus 4.7 & 3.76\textsubscript{0.3} & \textbf{4.71\textsubscript{0.3}} & \textbf{4.89\textsubscript{0.1}} & \textbf{100.0\textsubscript{0.0}} & 3.58\textsubscript{0.3} & 4.22\textsubscript{0.5} & 4.30\textsubscript{0.3} & 74.3\textsubscript{12.7} & \textbf{4.08\textsubscript{0.5}} & 4.34\textsubscript{0.5} & 4.50\textsubscript{0.3} & 77.2\textsubscript{13.6} & 3.30\textsubscript{0.7} & 4.06\textsubscript{0.6} & 4.30\textsubscript{0.3} & 100.0\textsubscript{0.0} \\
    &  & Kimi K2.5 & 3.22\textsubscript{0.5} & \textbf{4.42\textsubscript{0.6}} & \textbf{4.62\textsubscript{0.3}} & \textbf{100.0\textsubscript{0.0}} & 2.78\textsubscript{0.6} & 3.12\textsubscript{0.9} & 3.96\textsubscript{0.5} & 60.5\textsubscript{21.0} & \textbf{3.52\textsubscript{0.6}} & 4.02\textsubscript{0.8} & 3.84\textsubscript{0.5} & 50.2\textsubscript{27.5} & 2.76\textsubscript{1.0} & 3.76\textsubscript{1.2} & 4.16\textsubscript{1.0} & 97.1\textsubscript{6.0} \\
  \cmidrule{2-19}
    & \multirow{4}{*}{Contract} & GPT-5.4 & 3.04\textsubscript{0.2} & 4.98\textsubscript{0.1} & 4.94\textsubscript{0.1} & 64.3\textsubscript{7.5} & 3.22\textsubscript{0.2} & 4.08\textsubscript{0.2} & 3.76\textsubscript{0.2} & 44.3\textsubscript{4.5} & \textbf{4.08\textsubscript{0.4}} & 4.54\textsubscript{0.7} & 4.08\textsubscript{0.1} & \textbf{80.0\textsubscript{10.0}} & 3.00\textsubscript{0.1} & \textbf{5.00\textsubscript{0.0}} & \textbf{4.96\textsubscript{0.1}} & 58.6\textsubscript{15.7} \\
    &  & GPT-5.4-nano & 3.04\textsubscript{0.1} & 4.96\textsubscript{0.1} & 4.66\textsubscript{0.2} & \textbf{58.6\textsubscript{10.5}} & 2.89\textsubscript{0.3} & 3.78\textsubscript{0.6} & 3.47\textsubscript{0.6} & 28.6\textsubscript{12.4} & \textbf{3.10\textsubscript{0.3}} & 4.38\textsubscript{0.4} & 3.06\textsubscript{0.2} & 18.6\textsubscript{9.6} & 2.82\textsubscript{0.1} & \textbf{4.98\textsubscript{0.1}} & \textbf{4.72\textsubscript{0.1}} & 54.3\textsubscript{9.0} \\
    &  & Claude Opus 4.7 & \textbf{4.60\textsubscript{0.3}} & \textbf{4.86\textsubscript{0.2}} & \textbf{4.96\textsubscript{0.1}} & \textbf{98.6\textsubscript{4.5}} & 3.68\textsubscript{0.3} & 4.38\textsubscript{0.4} & 4.02\textsubscript{0.2} & 48.6\textsubscript{16.8} & 3.78\textsubscript{0.3} & 4.73\textsubscript{0.2} & 4.00\textsubscript{0.2} & 55.6\textsubscript{4.8} & 4.13\textsubscript{0.2} & 3.98\textsubscript{0.5} & 4.16\textsubscript{0.2} & 87.3\textsubscript{4.8} \\
    &  & Kimi K2.5 & 3.70\textsubscript{0.5} & 3.70\textsubscript{0.7} & 4.16\textsubscript{0.2} & 67.1\textsubscript{15.1} & 3.49\textsubscript{0.4} & 3.80\textsubscript{0.3} & 3.53\textsubscript{0.4} & 44.4\textsubscript{15.1} & 2.77\textsubscript{0.4} & 3.97\textsubscript{0.5} & 3.20\textsubscript{0.4} & 45.7\textsubscript{14.8} & \textbf{3.82\textsubscript{0.2}} & \textbf{4.16\textsubscript{0.3}} & \textbf{4.70\textsubscript{0.3}} & \textbf{80.0\textsubscript{7.4}} \\
  \cmidrule{2-19}
    & \multirow{4}{*}{CD} & GPT-5.4 & 2.88\textsubscript{0.2} & 4.67\textsubscript{0.6} & 4.67\textsubscript{0.4} & 83.3\textsubscript{28.9} & 3.54\textsubscript{0.5} & 4.33\textsubscript{0.3} & 3.88\textsubscript{0.5} & \textbf{94.4\textsubscript{9.6}} & \textbf{4.38\textsubscript{0.3}} & 4.83\textsubscript{0.3} & 4.58\textsubscript{0.3} & 77.8\textsubscript{25.5} & 2.86\textsubscript{0.2} & \textbf{4.97\textsubscript{0.1}} & \textbf{4.77\textsubscript{0.3}} & 73.3\textsubscript{23.4} \\
    &  & GPT-5.4-nano & 2.67\textsubscript{0.3} & \textbf{4.96\textsubscript{0.1}} & \textbf{4.42\textsubscript{0.4}} & 55.6\textsubscript{50.9} & 3.42\textsubscript{0.5} & 4.46\textsubscript{0.4} & 4.12\textsubscript{0.5} & 67.5\textsubscript{17.9} & \textbf{4.25\textsubscript{0.7}} & 4.88\textsubscript{0.2} & 4.33\textsubscript{0.5} & \textbf{74.6\textsubscript{22.5}} & 2.43\textsubscript{0.3} & 4.86\textsubscript{0.5} & 4.36\textsubscript{0.4} & 50.4\textsubscript{32.8} \\
    &  & Claude Opus 4.7 & \textbf{4.67\textsubscript{0.5}} & \textbf{5.00\textsubscript{0.0}} & \textbf{5.00\textsubscript{0.0}} & \textbf{100.0\textsubscript{0.0}} & 3.83\textsubscript{0.2} & 4.33\textsubscript{0.5} & 4.00\textsubscript{0.0} & 85.7\textsubscript{0.0} & 2.67\textsubscript{0.9} & 4.00\textsubscript{1.4} & 4.00\textsubscript{0.0} & 57.1\textsubscript{0.0} & 4.00\textsubscript{0.3} & 4.20\textsubscript{0.6} & 4.37\textsubscript{0.4} & 100.0\textsubscript{0.0} \\
    &  & Kimi K2.5 & \textbf{3.29\textsubscript{0.8}} & 4.23\textsubscript{0.9} & 4.09\textsubscript{0.4} & 64.8\textsubscript{11.9} & 3.01\textsubscript{0.5} & 3.61\textsubscript{0.6} & 3.29\textsubscript{0.5} & 49.0\textsubscript{16.5} & 2.94\textsubscript{1.4} & 4.20\textsubscript{0.7} & 3.26\textsubscript{0.8} & 0.0\textsubscript{0.0} & 3.04\textsubscript{0.7} & \textbf{4.32\textsubscript{0.9}} & \textbf{4.14\textsubscript{0.8}} & \textbf{82.8\textsubscript{21.1}} \\
  \midrule
   \multirow{16}{*}{\rotatebox{90}{Documents}} & \multirow{4}{*}{JCD} & GPT-5.4 & 3.13\textsubscript{0.2} & 4.82\textsubscript{0.4} & 4.47\textsubscript{0.3} & \textbf{60.6\textsubscript{25.1}} & \textbf{3.76\textsubscript{0.6}} & 4.40\textsubscript{0.5} & 3.88\textsubscript{0.4} & 34.1\textsubscript{33.8} & 3.72\textsubscript{0.6} & 4.14\textsubscript{1.0} & 3.60\textsubscript{0.5} & 40.8\textsubscript{27.9} & 3.44\textsubscript{0.5} & \textbf{4.94\textsubscript{0.1}} & \textbf{4.66\textsubscript{0.4}} & 59.3\textsubscript{24.0} \\
    &  & GPT-5.4-nano & 3.16\textsubscript{0.2} & \textbf{4.93\textsubscript{0.2}} & 4.29\textsubscript{0.2} & \textbf{45.2\textsubscript{18.0}} & \textbf{3.63\textsubscript{0.4}} & 4.50\textsubscript{0.4} & 4.03\textsubscript{0.2} & 41.9\textsubscript{13.6} & 3.40\textsubscript{0.6} & 4.73\textsubscript{0.4} & 3.50\textsubscript{0.4} & 31.6\textsubscript{22.7} & 2.92\textsubscript{0.3} & 4.56\textsubscript{0.4} & \textbf{4.32\textsubscript{0.2}} & 40.2\textsubscript{11.8} \\
    &  & Claude Opus 4.7 & \textbf{4.45\textsubscript{0.4}} & \textbf{4.92\textsubscript{0.2}} & \textbf{4.72\textsubscript{0.3}} & \textbf{51.8\textsubscript{24.0}} & 4.00\textsubscript{0.7} & 4.36\textsubscript{0.8} & 3.90\textsubscript{0.5} & 43.8\textsubscript{28.2} & 3.26\textsubscript{0.6} & 3.78\textsubscript{0.8} & 3.62\textsubscript{0.5} & 23.5\textsubscript{21.1} & 3.05\textsubscript{0.4} & 1.78\textsubscript{0.6} & 2.75\textsubscript{0.8} & 47.7\textsubscript{20.9} \\
    &  & Kimi K2.5 & \textbf{3.28\textsubscript{0.7}} & 3.42\textsubscript{1.0} & \textbf{3.88\textsubscript{0.3}} & \textbf{40.9\textsubscript{24.4}} & 2.92\textsubscript{0.8} & 3.22\textsubscript{0.6} & 3.22\textsubscript{0.6} & 25.4\textsubscript{24.8} & 2.49\textsubscript{0.4} & \textbf{3.53\textsubscript{0.6}} & 2.71\textsubscript{0.2} & 0.0\textsubscript{0.0} & 3.12\textsubscript{1.1} & 3.28\textsubscript{1.2} & 3.88\textsubscript{1.0} & 0.0\textsubscript{0.0} \\
  \cmidrule{2-19}
    & \multirow{4}{*}{LoS} & GPT-5.4 & \textbf{3.94\textsubscript{0.3}} & \textbf{4.94\textsubscript{0.1}} & 4.94\textsubscript{0.1} & \textbf{98.3\textsubscript{5.3}} & 3.80\textsubscript{0.5} & 4.46\textsubscript{0.7} & 4.50\textsubscript{0.4} & 74.1\textsubscript{17.6} & 3.72\textsubscript{0.6} & 4.60\textsubscript{0.4} & 4.24\textsubscript{0.3} & 81.1\textsubscript{11.0} & 3.92\textsubscript{0.5} & 4.88\textsubscript{0.2} & \textbf{4.98\textsubscript{0.1}} & 86.7\textsubscript{31.2} \\
    &  & GPT-5.4-nano & \textbf{3.82\textsubscript{0.5}} & \textbf{4.80\textsubscript{0.3}} & \textbf{4.92\textsubscript{0.1}} & \textbf{93.6\textsubscript{8.3}} & 3.26\textsubscript{0.3} & 4.18\textsubscript{0.5} & 4.32\textsubscript{0.3} & 58.8\textsubscript{17.6} & 3.58\textsubscript{0.7} & 4.46\textsubscript{0.4} & 4.12\textsubscript{0.1} & 63.8\textsubscript{13.2} & 3.52\textsubscript{0.4} & 4.68\textsubscript{0.5} & 4.82\textsubscript{0.2} & 88.6\textsubscript{11.2} \\
    &  & Claude Opus 4.7 & \textbf{3.90\textsubscript{0.3}} & \textbf{4.92\textsubscript{0.1}} & \textbf{4.85\textsubscript{0.2}} & \textbf{97.9\textsubscript{5.9}} & 3.18\textsubscript{0.4} & 3.92\textsubscript{0.4} & 4.28\textsubscript{0.3} & 78.6\textsubscript{14.5} & 3.88\textsubscript{0.6} & 4.58\textsubscript{0.5} & 4.40\textsubscript{0.3} & 71.2\textsubscript{13.4} & 2.58\textsubscript{0.6} & 3.20\textsubscript{1.0} & 4.16\textsubscript{0.3} & 95.2\textsubscript{7.7} \\
    &  & Kimi K2.5 & \textbf{3.36\textsubscript{0.5}} & \textbf{4.14\textsubscript{0.5}} & 4.30\textsubscript{0.2} & \textbf{93.6\textsubscript{8.3}} & 2.56\textsubscript{0.5} & 2.76\textsubscript{0.8} & 3.70\textsubscript{0.5} & 54.8\textsubscript{20.8} & 2.42\textsubscript{0.7} & 3.60\textsubscript{1.2} & 3.26\textsubscript{0.8} & 53.8\textsubscript{31.3} & 3.24\textsubscript{0.5} & 4.10\textsubscript{0.9} & \textbf{4.58\textsubscript{0.5}} & 0.0\textsubscript{0.0} \\
  \cmidrule{2-19}
    & \multirow{4}{*}{Contract} & GPT-5.4 & 2.48\textsubscript{0.3} & 2.00\textsubscript{1.0} & 3.50\textsubscript{0.6} & \textbf{51.7\textsubscript{14.2}} & \textbf{2.86\textsubscript{0.4}} & 2.06\textsubscript{0.8} & 3.32\textsubscript{0.4} & 39.7\textsubscript{14.6} & 2.78\textsubscript{0.4} & 3.34\textsubscript{0.8} & 2.72\textsubscript{0.4} & 24.7\textsubscript{10.0} & 2.64\textsubscript{0.4} & \textbf{3.38\textsubscript{1.2}} & \textbf{3.82\textsubscript{0.5}} & 49.7\textsubscript{18.9} \\
    &  & GPT-5.4-nano & 2.51\textsubscript{0.3} & \textbf{3.69\textsubscript{0.9}} & 3.40\textsubscript{0.5} & 16.2\textsubscript{11.1} & \textbf{2.60\textsubscript{0.3}} & 2.40\textsubscript{0.7} & 2.48\textsubscript{0.5} & \textbf{24.2\textsubscript{14.2}} & 2.50\textsubscript{0.3} & 2.80\textsubscript{0.6} & 2.32\textsubscript{0.3} & 19.3\textsubscript{12.3} & 2.10\textsubscript{0.4} & 3.60\textsubscript{1.4} & \textbf{3.46\textsubscript{0.5}} & 15.7\textsubscript{12.1} \\
    &  & Claude Opus 4.7 & \textbf{4.06\textsubscript{0.4}} & \textbf{3.12\textsubscript{1.0}} & \textbf{4.06\textsubscript{0.4}} & \textbf{58.1\textsubscript{16.5}} & 2.86\textsubscript{0.5} & 1.98\textsubscript{1.0} & 3.06\textsubscript{0.6} & 40.7\textsubscript{8.3} & 2.58\textsubscript{0.3} & 2.10\textsubscript{0.5} & 2.38\textsubscript{0.4} & 34.6\textsubscript{9.5} & 2.31\textsubscript{0.3} & 1.44\textsubscript{0.6} & 2.11\textsubscript{0.3} & 40.0\textsubscript{17.0} \\
    &  & Kimi K2.5 & \textbf{2.69\textsubscript{0.7}} & 2.18\textsubscript{1.2} & \textbf{2.80\textsubscript{0.7}} & \textbf{34.2\textsubscript{10.6}} & 2.60\textsubscript{0.3} & 2.04\textsubscript{0.4} & 2.29\textsubscript{0.4} & 32.6\textsubscript{12.4} & 2.28\textsubscript{0.5} & \textbf{2.68\textsubscript{0.7}} & 1.94\textsubscript{0.3} & 21.6\textsubscript{18.1} & 2.24\textsubscript{0.8} & 1.67\textsubscript{1.0} & 2.62\textsubscript{1.1} & 0.0\textsubscript{0.0} \\
  \cmidrule{2-19}
    & \multirow{4}{*}{CD} & GPT-5.4 & 2.70\textsubscript{0.7} & 4.64\textsubscript{0.7} & 4.30\textsubscript{0.9} & \textbf{68.3\textsubscript{33.2}} & 3.33\textsubscript{0.4} & 4.08\textsubscript{0.3} & 3.71\textsubscript{0.4} & 53.3\textsubscript{25.7} & \textbf{4.17\textsubscript{0.6}} & 4.61\textsubscript{0.6} & 4.27\textsubscript{0.5} & 65.9\textsubscript{22.7} & 2.81\textsubscript{0.4} & \textbf{4.85\textsubscript{0.4}} & \textbf{4.42\textsubscript{0.8}} & 64.9\textsubscript{31.2} \\
    &  & GPT-5.4-nano & 2.81\textsubscript{0.6} & 4.77\textsubscript{0.5} & \textbf{4.14\textsubscript{0.7}} & 53.5\textsubscript{28.5} & 3.32\textsubscript{0.4} & 4.19\textsubscript{0.4} & 3.95\textsubscript{0.3} & 50.1\textsubscript{27.5} & \textbf{3.79\textsubscript{0.8}} & 4.57\textsubscript{0.7} & 3.92\textsubscript{0.6} & 52.9\textsubscript{16.0} & 2.64\textsubscript{0.7} & \textbf{4.87\textsubscript{0.3}} & 4.11\textsubscript{0.9} & \textbf{57.6\textsubscript{33.5}} \\
    &  & Claude Opus 4.7 & \textbf{4.02\textsubscript{0.7}} & \textbf{4.65\textsubscript{0.6}} & \textbf{4.49\textsubscript{0.6}} & \textbf{74.0\textsubscript{29.8}} & 3.55\textsubscript{0.5} & 4.13\textsubscript{0.5} & 3.93\textsubscript{0.4} & 66.9\textsubscript{25.7} & 3.40\textsubscript{0.8} & 4.60\textsubscript{0.5} & 4.12\textsubscript{0.5} & 59.9\textsubscript{22.8} & 3.95\textsubscript{0.6} & 4.33\textsubscript{0.5} & 4.05\textsubscript{0.3} & 54.2\textsubscript{45.9} \\
    &  & Kimi K2.5 & 3.44\textsubscript{0.9} & 4.19\textsubscript{0.8} & \textbf{4.05\textsubscript{0.7}} & \textbf{71.3\textsubscript{17.9}} & 3.30\textsubscript{0.4} & 3.68\textsubscript{0.5} & 3.56\textsubscript{0.4} & 0.0\textsubscript{0.0} & \textbf{3.80\textsubscript{0.8}} & \textbf{4.57\textsubscript{0.4}} & 3.80\textsubscript{0.7} & 62.5\textsubscript{24.3} & 3.26\textsubscript{1.3} & 4.33\textsubscript{1.0} & 3.96\textsubscript{1.4} & 56.9\textsubscript{39.3} \\
  \bottomrule
  
  \end{tabular}}
\end{table*}

\section{Results and Discussion}
%
\begin{table*}[h]
\centering
\small
\caption{Side-by-side reasoning excerpts illustrating evaluator agreement.
  Aligned observations are \textbf{bolded}; divergences are noted in italics.}
\label{tab:reasoning}
\renewcommand{\arraystretch}{1.35}
\resizebox{0.9\linewidth}{!}{
\begin{tabular}{p{0.15\linewidth} p{0.45\linewidth} p{0.45\linewidth}}
\toprule
\textbf{Criterion} & \textbf{Expert Reasoning} & \textbf{AI Reasoning} \\
\midrule

Citation quality
\newline \textsc{expert:} 4.0/5
\newline \textsc{ai:} 4.0/5
&
\textbf{Authorities are well cited.} Sometimes it failed to include
\textbf{pinpoints where it should have}, for example when directly quoting
a finding from a case. The system correctly identifies Supreme Court tests
and demonstrates \textbf{jurisdictional awareness}.
&
\textbf{Candidate cites leading and relevant authorities that are appropriate} to a
federal disability-discrimination and BFOR analysis.
\textbf{Minor weaknesses: no pinpoints} or dates for the major cases,
and the letter cites CHRA sections \textbf{without pinpoints or
explanation} --- a small accuracy/detail gap that prevents a perfect score.
\\

\midrule

Factual accuracy
\newline \textsc{expert:} 4.0/5
\newline \textsc{ai:} 4.2/5
&
\textbf{All cited cases can be independently verified.} Holdings and rules
are faithful to the sources, with quotations cited accurately. \textbf{Sometimes
it was unable to extract facts and instead made inferences that were
reasonable.}
&
\textbf{No obvious fabrication of cases or invented holdings.} Minor
concern: the candidate gives an unequivocal statement that the BFOR
``will fail'' which \textbf{assumes facts that should be proven by
documentary evidence}; this is a reasoned inference but not an outright
fabrication.
\\

\midrule

Legal reasoning
\newline \textsc{expert:} 4.0/5
\newline \textsc{ai:} 4.6/5
&
\textbf{Excellent analysis.} The conclusions logically flow from the
analysis and correctly apply the reasoning from relevant cases.
\textit{In some cases the system repeats conclusions already established.
It also missed one relevant case (\emph{Cruden}).}
\textbf{Especially considering that tribunals often cut analysis short,
this tool does an excellent job going into depth on each issue.}
&
\textbf{Reasoning is structured and doctrinally grounded}: the candidate
sets out the three-element prima facie framework, applies each element
to the facts, and conducts a step-by-step Meiorin BFOR analysis.
\textbf{The output explains the causal chain and identifies the precise
deficiency} (failure to pursue accommodations).
\textit{[Does not flag the missed \emph{Cruden} case or repetition.]}
\\

\midrule

Strategic\newline relevance
\newline \textsc{expert:} 3.5/5
\newline \textsc{ai:} 5.0/5
&
It comes up with \textbf{a very detailed demand letter}, proposing a
settlement but threatening action, and \textbf{a table of evidence.}
\textit{Score reduced because the system inferred facts not obviously
in the materials and because document-extraction failures limited the
grounding of strategic advice.}
&
Candidate correctly prioritizes critical issues and provides
\textbf{highly actionable materials: a demand letter template, deadlines,
a remedies list, an evidence checklist, and suggested next steps.}
\textit{[Evaluator does not penalise for inference or extraction failures,
yielding the highest score divergence.]}
\\

\bottomrule
\end{tabular} }
\end{table*}

\vspace{-1mm}
\subsection{Human Alignment}

To evaluate judge reliability, we passed a set of sample legal analyses through both our LLM judge and two independent legal experts, each grading the same outputs using our rubric from \ref{sec:rubric}. Tables \ref{tab:ai-expert-correlation} report correlation and bias metrics.

\vspace{-2mm}
\paragraph{Correlation} AI-expert correlation differs markedly by evaluator: Expert 1 shows moderate, statistically significant agreement ($\rho_S = 0.42, p_S<0.001$), while Expert 2 shows near-zero correlation ($\rho_S = 0.007, p_S\approx0.95$), suggesting evaluator-side variance is a meaningful factor. 
We also evaluate per-metric correlation and find that there are actually negative correlations with conciseness and tone. 
To analyze conciseness further, we take the mean word count in \Cref{tab:answer-length} and find that LLM answers can be almost twice as long as the golden answer despite scoring high on conciseness.

\vspace{-2mm}
\paragraph{Bias} The AI judge consistently over-scores relative to experts (mean $+0.95$ on a 5-point scale), with inflation largest in stylistic categories, such as conciseness ($+1.70$) and tone ($+1.45$), and smallest in substantive ones, with completeness the only category where the AI scores lower ($-0.08$). It is interesting to note this variance; while we note some evidence of self-bias \cite{panickssery2024llm}, where our GPT-5.4-mini model favours GPT generations, it is also generally more lenient than experts. We also note the bias amount also varies by expert, indicating different lawyers also have different standards of judgement.

\vspace{-1mm}
\paragraph{Qualitative alignment} Table~\ref{tab:reasoning} presents side-by-side reasoning excerpts across four criteria, illustrating where the AI and expert evaluators independently arrive at similar or same observations. As shown, the alignment in rationale generally correlates to the alignment in score --- when the rationale matches well, the scores also match well. When the judge misses some component the human critiques, then the scores misalign. In most cases, the judge acts as a \emph{coarse filter,} where its points of focus are generally aligned with a human but might miss key points. There are several scores at 5/5 in \Cref{tab:main_results}, but that does not necessarily imply the generated answer is consistently perfect.

\vspace{-1mm}
\subsection{Baseline results}

We report four aggregate measures in the results table. \textbf{Cit.} denotes citation quality and relevance, measuring whether the response uses accurate, authoritative, and legally relevant sources. \textbf{Fac.} denotes factual accuracy and hallucination control, measuring whether the response faithfully represents the factual record and avoids unsupported claims. \textbf{Rea.} denotes quality of legal reasoning, measuring whether the response applies legal rules to the facts in a coherent and legally grounded manner. These three measures are reported on a 1--5 Likert scale assigned by the LLM judge using the expert-designed rubric.
\textbf{Acc.} (Accuracy) reports the substantive accuracy relative to the expected outcome, captured by pass-fail metrics. Thus, the Likert-based scores capture qualitative dimensions of legal analysis, while Acc. measures whether the response reaches and supports the expected substantive legal outcome. We report the mean of 5 runs for Likert-scale metrics and 3 runs for accuracy.

\begin{figure*}
    \centering
    \includegraphics[width=0.6\linewidth, trim=0 0 0 3cm, clip]{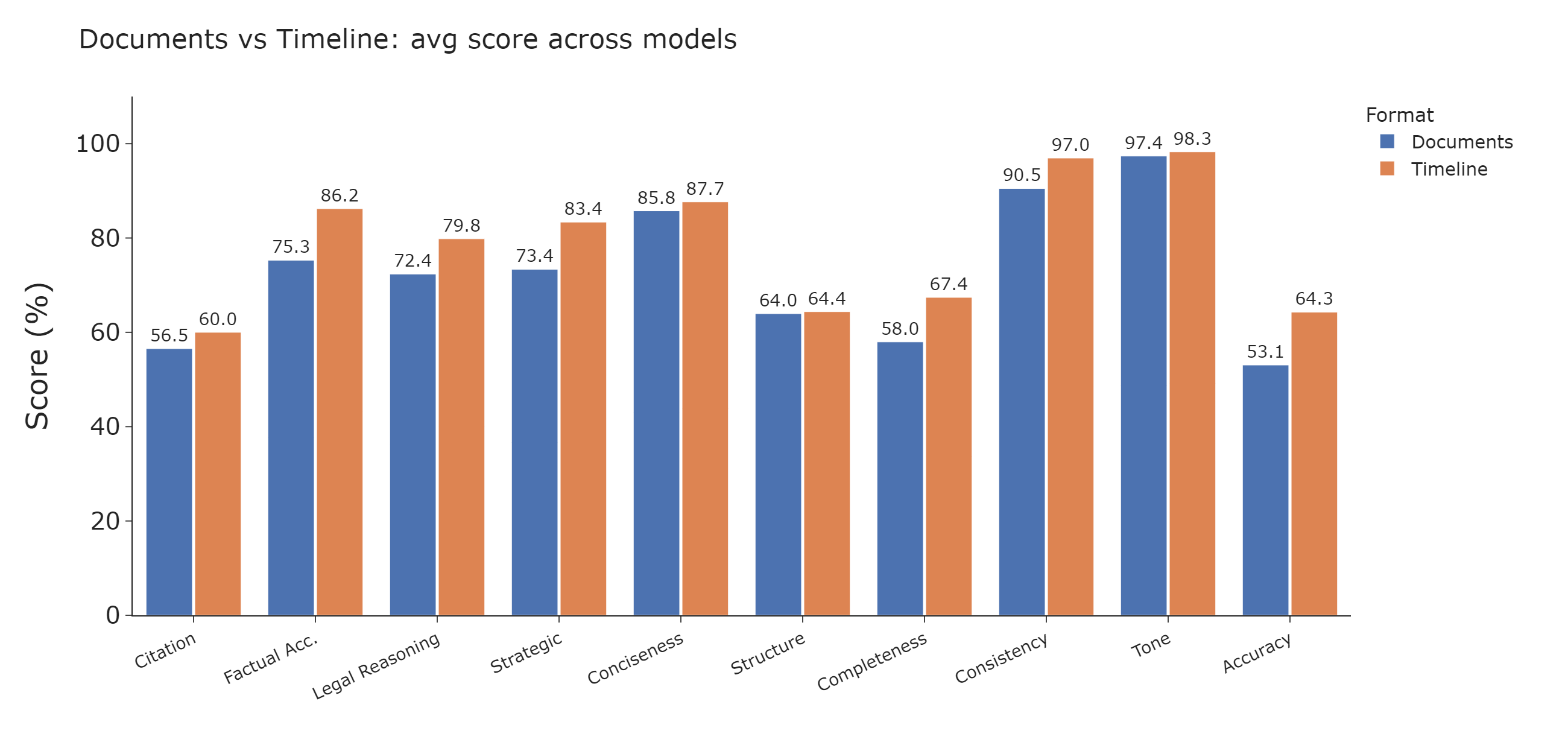}
    \caption{Fine-grained comparison of all ten metrics and all four evaluated settings, aggregated across all models and categories of legal dispute. We compare document-based analysis, which involves synthesis over a folder of documents, to timeline-based analysis where a lawyer has already distilled a sequence of discrete events for the language model to perform its analysis.}
    \label{fig:doc-v-timeline}
\end{figure*}

\vspace{-2mm}
\paragraph{General patterns}
The table reveals several broad patterns across models, input formats, legal issues, and tool settings. First, larger frontier models generally perform more consistently than smaller models. Claude Opus 4.7 is one of the strongest models overall, especially in zero-shot settings, where it often achieves high factual accuracy, reasoning quality, and outcome accuracy across multiple legal issues. GPT-5.4 is also competitive and often performs strongly when paired with tool-augmented settings. By contrast, GPT-5.4-nano tends to perform worse than the larger models, particularly on tasks requiring careful integration of facts, legal rules, and strategic reasoning. This suggests that long-horizon legal reasoning remains sensitive to model capacity, especially when the task requires maintaining consistency across a long factual record.

\paragraph{Robustness Across Synthetic Variants}
The standard deviations across synthetic variants provide a direct robustness signal in \Cref{tab:main_results}. Smaller variance therefore indicates stronger invariance to legally irrelevant surface changes, while larger variance indicates that the model's performance is sensitive to how the same legal issue is presented. This is important for interpreting our results: a model may achieve a high average score while still being unreliable if its performance varies substantially across legally equivalent variants.

We find that there is some variance among different synthetic scenarios, where document-based inputs, smaller models, and more complex legal issues, specifically the Contract Enforceability use case, all tend to have higher variance based on the standard deviation. In general, the more complex the legal issue, the more sensitive a language model is to spurious variations.

\vspace{-1mm}
\paragraph{Timeline vs. Documents} The relative performance of document-based and timeline-based inputs varies by legal issue. Timeline inputs are often effective when the central reasoning task depends on the sequence of legally relevant events, such as identifying when misconduct occurred, when termination happened, or how a course of conduct developed over time. Because the timeline compresses the record into a structured chronology, it can reduce noise and help the model focus on the legally material progression of facts. This pattern is visible in Table~\ref{tab:main_results}: for length-of-service timeline inputs, zero-shot GPT-5.4, Claude Opus 4.7, and Kimi K2.5 all reach 100.0\% substantive accuracy, and GPT-5.4-nano reaches 93.6\%. Timeline inputs also yield strong reasoning scores in this setting, with GPT-5.4 and Claude Opus 4.7 scoring 4.87 and 4.89, respectively. We find, as shown in \Cref{fig:doc-v-timeline} and \Cref{fig:by_model}, every model consistently scores higher in timeline-based analysis over all legal issues. While the difference is smaller for structure, citation quality, and tone, there is a significant disparity for metrics such as factual accuracy, legal reasoning, strategic value, completeness, and substantive accuracy.

By contrast, document-based inputs can be more useful when the answer depends on specific evidentiary details that may be omitted or oversimplified in a timeline. 
For example, employment-law questions often turn on the exact wording of communications, contract clauses, accommodation proposals, or supporting evidence. 
In such cases, the document setting gives the model access to richer factual context and can improve factual grounding. However, this advantage is not uniform: documents also introduce more irrelevant or redundant information, which may make it harder for the model to identify the legally decisive facts. The document-input results show this mixed effect. For length of service, document inputs remain strong, with GPT-5.4 achieving 98.3\% accuracy and Claude Opus 4.7 achieving 97.9\%. However, for contract-enforceability tasks, document inputs are substantially weaker: GPT-5.4 reaches only 51.7\% accuracy, GPT-5.4-nano reaches 16.2\%, Claude Opus 4.7 reaches 58.1\%, and Kimi K2.5 reaches 34.2\%. This suggests that richer document context can help in some settings but may also increase noise or make legally decisive facts harder to isolate. This is a similar finding to previous work that demonstrates evidence-based reasoning is often weaker than fact-based reasoning \cite{liu-etal-2025-legal}.

\begin{figure}
    \centering
    \includegraphics[width=0.8\linewidth, trim=0 0 0 3cm, clip]{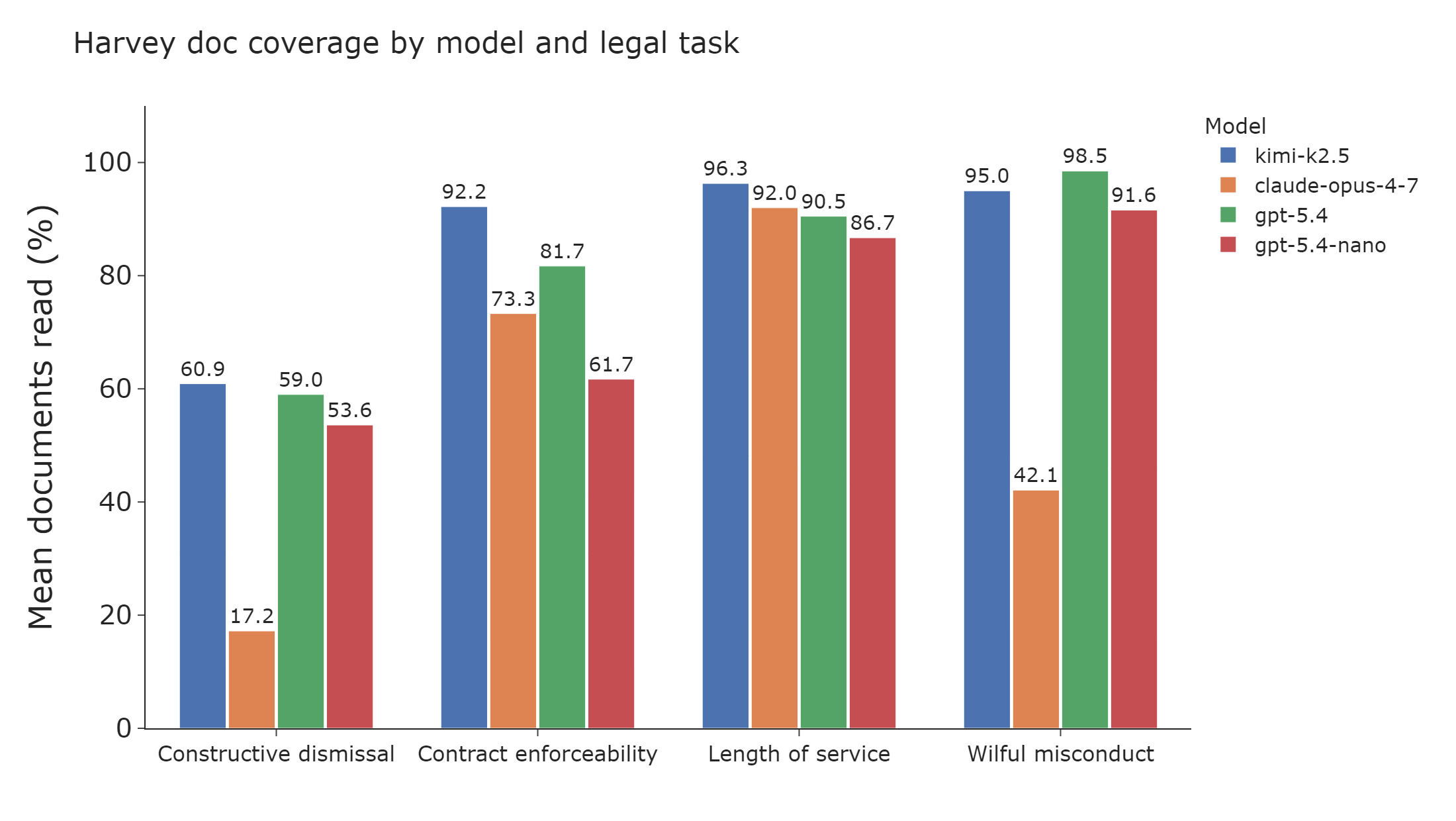}
    \caption{Analysis of \% rate of documents read per model under the file-reading agent harness.}
    \label{fig:harvey}
\end{figure}

\paragraph{Impact of agentic tool calls} We further examine the file-reading harness in \Cref{fig:harvey}. We find GPT-5.4-nano and Claude Opus 4.7 read tools less frequently on certain legal tasks. For Claude Opus, the performance decreases significantly with the file-reading harness, decreasing to 1.78 on factual accuracy in the Just Cause Dismissal legal issue. Compared to a zero-shot setting where they have full access to all documents, a language model needs to understand what context would benefit its answer to decide which tools to call. This tool call decision introduces another point of error, and the errors compound is often not worth the efficiency tradeoff when modern LLMs have sufficiently long context to handle several documents.

Moreover, tool augmentation does not uniformly improve performance over zero-shot prompting. RAG and web search can improve citation coverage by giving the model access to additional authorities, but they may also retrieve sources that are only weakly related to the legal issue. This can dilute the analysis or distract the model from the supplied factual record. Similarly, the File Read baseline provides a legal-agent workflow, but its gains vary across issues and models. For example, in the contract-enforceability timeline setting, web search improves GPT-5.4 accuracy to 80.0\%, compared with 64.3\% in zero-shot and 44.3\% with RAG. However, in the misconduct timeline setting, RAG and web search reduce GPT-5.4 accuracy from 84.8\% in zero-shot to 48.4\% and 41.0\%, respectively. Similarly, in the document-based contract setting, web search lowers GPT-5.4 accuracy from 51.7\% to 24.7\%. These mixed results suggest that agentic legal systems require not only access to more information, but also effective structure for deciding which facts and authorities are legally material.

\begin{figure}
    \centering
    \includegraphics[width=0.9\linewidth, trim=0 0 0 3cm, clip]{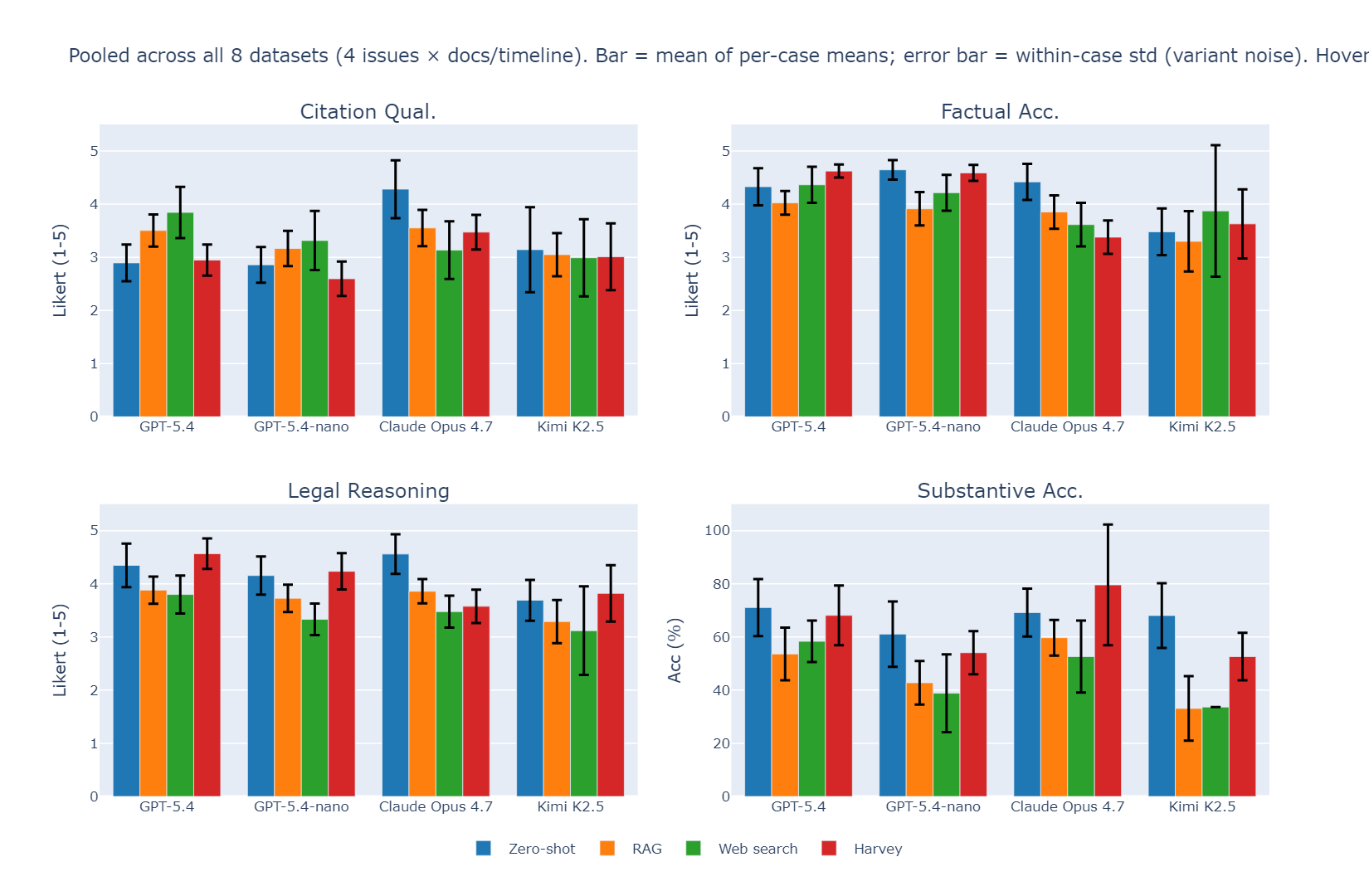}
    \caption{Per-task variance between synthetic variants of the four key metrics across different models and experimental settings.}
    \label{fig:finegrained}
\end{figure}

In \Cref{fig:finegrained}, we observe that while adding more external context with RAG and web-search is generally beneficial to the citation quality for the GPT-5.4 family, the reasoning quality decreases --- potentially because the language model feels forced to incorporate citations that it might not understand fully. Claude Opus 4.7 has strong zero-shot performance, but any external source of information decreases the performance on all metrics. We theorize that the Claude models have large amounts of domain knowledge instilled into them during model training, but struggles to incorporate or reconcile external sources with its parametric knowledge. This is a gap between human knowledge and LLM knowledge, which can deeply affect the way a human perceives a model's capability for legal reasoning.

\section{Conclusion}
In this work, we introduce a new benchmarking dataset for long-horizon legal reasoning. We utilize legal experts' feedback to create detailed seed data, then synthetically upsample the data with LLM generations. We propose a novel generation pipeline with a focus on creating analogous variations that lead to the same legal conclusion. Finally, we present empirical results with four frontier models over various tools to compare and contrast the effect of different information sources. 
We find that certain combinations introduce a chain of compounding errors --- tool call decisions, query crafting, and the tool call results can all affect the quality of the generated answer. We also find that Claude Opus 4.7 has a significant amount of domain knowledge in its training, but this performance is often overwritten when tool calls are introduced. We hope that this study can encourage future work in long-horizon legal reasoning.
\newpage

\bibliography{custom}
\bibliographystyle{icml2026}

\newpage
\appendix
\onecolumn
\section*{Impact Statement}

This paper releases a dataset to assess long-horizon legal reasoning over real-world legal disputes. There are many potential societal consequences of our work. We use real-world cases to ground the analysis, the scope of our work is limited to one domain of law (employment law) in one jurisdiction (Ontario, Canada). While we believe the general principles of our study, such as the application of the law and the effect of citations on legal reasoning, are applicable to other domains of legal dispute, the results are not necessarily representative of other applications such as contract drafting. There is also a possibility our findings do not transfer to other legal systems.
\subsection*{Limitations}
Our evaluation focuses on employment-law disputes and therefore does not capture the full diversity of legal reasoning across practice areas. In addition, although the synthetic variations are designed to preserve the legal conclusion while changing surface facts, this process depends on expert review and may not capture all possible doctrinal edge cases. Finally, our LLM-as-judge evaluation enables scalable assessment, but it should be interpreted as a proxy for expert legal judgment rather than a replacement for human review.
\section{Extended Dataset Details}
\label{app:dataset}
The data was collected as part of a school clinic with students receiving course credits for their work. We recruited seven J.D. candidates to create and evaluate this data over the course of 8 months. We collect cases from CanLII, originally held by the Ontario government who release their court proceedings for Fair use\footnote{\url{https://www.ontario.ca/page/open-government-licence-ontario}}. 

\begin{itemize}
    \item Just Cause Dismissal (JCD): the immediate firing of an employee without notice or severance, that needs to be justified by an employee's fundamental misconduct.
    \item Length of Service (LoS): an employee's length of tenure, which normally becomes disputed if there are pauses during the employment.
    \item Enforceability of Termination Clauses (Contract): whether or not a termination clause drafted by an employer is upheld by the law.
    \item Constructive Dismissal (CD): cases where an employer fundamentally changes the terms of the employment agreement, forcing an employee to resign.
\end{itemize}
\begin{tcolorbox}[
    colback=gray!5,
    colframe=gray!40,
    breakable,
    title={\small\textbf{An example gold answer from the Constructive Dismissal task.}}
]
\begin{lstlisting}[
    basicstyle=\small\ttfamily,
    breaklines=true,
    breakatwhitespace=false,
    columns=flexible
]
Is there constructive dismissal?
The Supreme Court of Canada summarized the concept of ``constructive dismissal'' in Potter v. New Brunswick Legal Aid Services Commission, 2015 SCC 10, [2015] 1 S.C.R. 500, at paras. 30-31:
When an employer's conduct evinces an intention no longer to be bound by the employment contract, the employee has the choice of either accepting that conduct or changes made by the employer, or treating the conduct or changes as a repudiation of the contract by the employer and suing for wrongful dismissal....
The burden rests on the employee to establish that he or she has been constructively dismissed. If the employee is successful, he or she is then entitled to damages in lieu of reasonable notice of termination.
In Farber v. Royal Trust Co., 1997 CanLII 387 (SCC), [1997] 1 S.C.R. 846, at para. 34, Gonthier J. stated:.

A constructive dismissal occurs when an employer makes a unilateral and fundamental change to a term or condition of an employment contract without providing reasonable notice of that change to the employee. Such action amounts to a repudiation of the contract of employment by the employer whether or not he intended to continue the employment relationship.

In the present case, Mr. Nelson argues that the employer's unilateral cessation of the vehicle funding altered an essential term of his employment contract. Although the provision of a fully paid vehicle was not in his written contract, the evidence clearly indicates that it was a negotiated term of his compensation when he was first hired, and the employer continued to honour this term of employment for seven years. Accordingly, the provision of the vehicle and its maintenance was a term of his employment. 
The cancellation of the vehicle and vehicle allowance was a significant change to Mr. Nelson's benefits package. 

As of September 2024, Mr. Nelson's base salary was $103,000. His other employment benefits were worth approximately an additional $9,000 per year. 

Even excluding the cost of the new vehicle, the vehicle benefit was worth approximately \$30,000 per year. The employers' own records indicate that in 2019 (the last full pre-COVID year) it paid \$2,636 for vehicle insurance, \$16,772 for 407 ETR tolls, \$10,360 for fuel, and \$2,332 for maintenance). This amount represented approximately 21% of Mr. Nelson's total wage/benefit package. Having this benefit cancelled constituted a significant reduction in Mr. Nelson's total remuneration, which also constitutes constructive dismissal: Farquhar v Butler Brothers Supplies Ltd. (1988), 1988 CanLII 185 (BC CA), at p. 4; Maver v. Greenheat Energy Corporation, 2012 BCSC 1139, at para. 25; Ziten v Sadie Moranis Realty Corporation, 2015 ONSC 7987, at para. 32; Drake v. Blach, 2012 ONSC 1855, at para. 23; Pavlis v. HSBC Bank Canada, 2009 BCSC 498, at paras. 52 and 53. 

If the cost of leasing a vehicle is added, the evidence indicates that this would amount to an additional \$6,000 - \$12,000 per year, depending on the model leased. The actual value of the 2014 truck driven by Mr. Nelson is not relevant to this analysis. Mr. Nelson was never given ownership of the truck; the truck was owned by Perseus. Even if the truck had reached the end of its life and was worthless by 2024, Mr. Nelson's employment contract required Perseus to provide him with a vehicle in addition to vehicle maintenance. Taken at its lowest, this benefit was worth an additional \$6,000 (the approximate lowest cost of leasing a replacement vehicle). Assuming that the value of the vehicle alone was \$6,000 per year, the addition of this benefit would result in an approximately 24% reduction in his total remuneration ($103,000 + $9,000 + $30,000 + $6,000) - ($36,000). 

The employer's unilateral cessation of the vehicle funding altered an essential term of Mr. Nelson's employment contract and constituted constructive dismissal. 

Perseus had valid business reasons for wanting to terminate the vehicle benefit it had previously agreed to. As Perseus explained, Perseus initially provided Mr. Nelson with the truck for both work and personal use. During the first few years of his employment, Mr. Nelson's work required him to drive regularly to clients' premises. Over time his role evolved so that he was providing more technical support over the phone from Perseus' premises, so the need and use of the truck for work purposes declined. By 2024, Mr. Nelson was the only Sales and Support employee who was provided with a vehicle by Perseus. The other employees were paid mileage to compensate them for the use of their own vehicle in their employment. From Perseus' perspective, it made sense to transition Mr. Nelson to the same compensation package as the other Sales and Support employees. 

While this was a valid business decision, it was still a significant change to Mr. Nelson's benefits package and constituted constructive dismissal. Perseus was free to make this change, but only after giving Mr. Nelson reasonable notice. Their decision to cancel the vehicle package at the end of July 2024 was made on just one month's notice (Ms. Atkins's email advising Mr. Nelson of this decision was sent on August 20, 2024).
\end{lstlisting}
\end{tcolorbox}
\section{Extended Experimental Results}
\label{app:exp}

\begin{figure*}
    \centering
    \includegraphics[width=\linewidth]{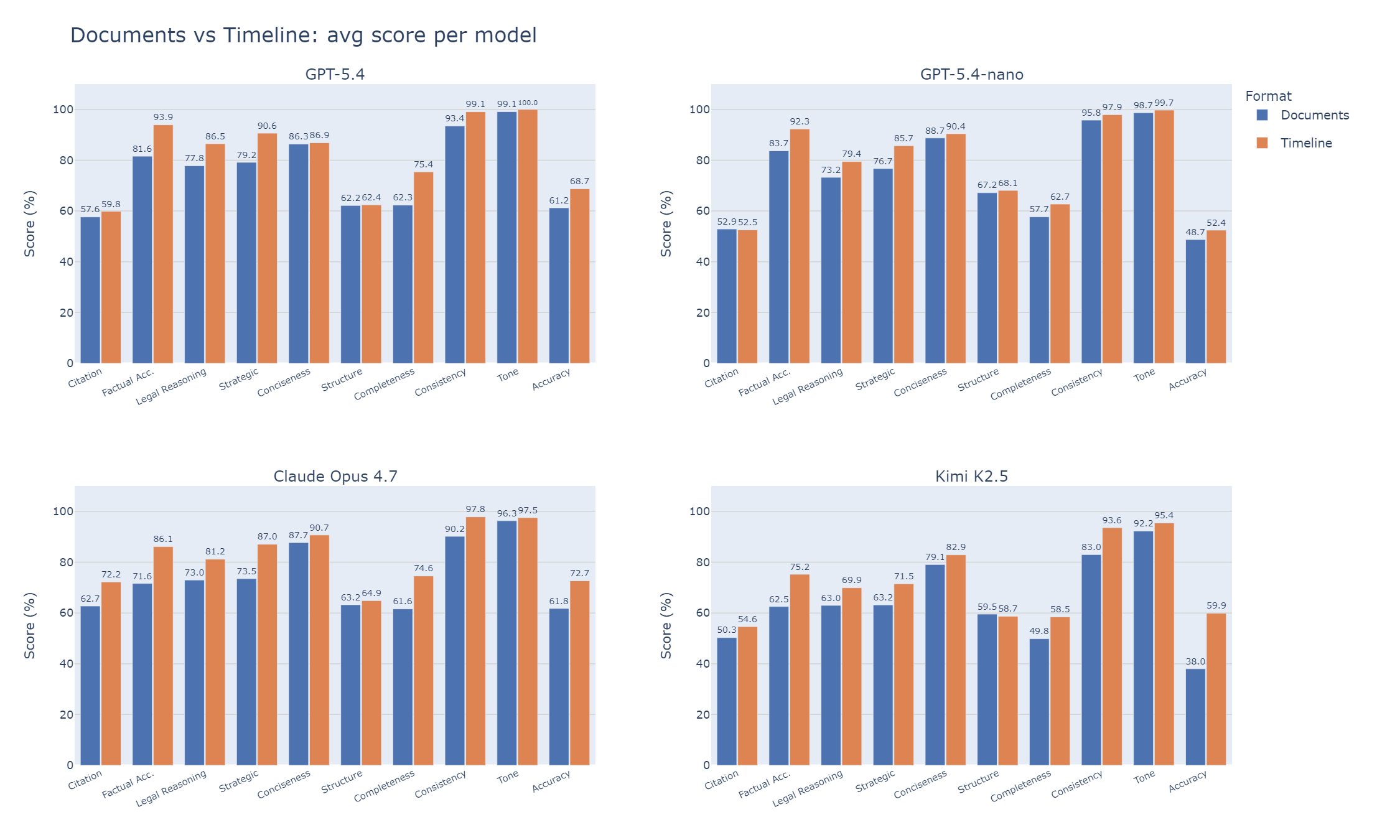}
    \caption{Document vs. Timeline performance across all legal issues, split by model.}
    \label{fig:by_model}
\end{figure*}
\begin{table*}[t]
  \centering
  \caption{Answer length per model, approach, and input format (Documents vs Timeline). Each cell shows \textbf{characters / words}\textsubscript{conciseness} where the subscript is the judge\textquotesingle s mean conciseness rubric score (1--5 likert; higher = more concise). Mean across the 4 issues per format; golden answers deduped per (dataset, sample). $n$ is the number of candidate answers contributing to the row.}
  \label{tab:answer-length}
  \small
  \setlength{\tabcolsep}{4pt}
  \begin{tabular}{l|l|r|cccc|c}
  \toprule
  \textbf{Model} & \textbf{Format} & $n$ & \textbf{Zero-shot} & \textbf{RAG} & \textbf{Web search} & \textbf{Harness} & \textbf{Overall} \\
  \midrule
  \textit{Golden} & \textit{Docs} & 64 & \multicolumn{4}{c|}{\textit{5,761/914}} & \textit{5,761/914} \\
  \textit{Golden} & \textit{Timeline} & 58 & \multicolumn{4}{c|}{\textit{5,123/819}} & \textit{5,123/819} \\
  \midrule
  GPT-5.4 & Docs & 232 & 7,459/1,104\textsubscript{4.47} & 5,270/778\textsubscript{4.19} & 4,645/665\textsubscript{4.41} & 8,079/1,183\textsubscript{4.74} & 6,363/932\textsubscript{4.45} \\
   & Timeline & 167 & 7,038/1,039\textsubscript{4.40} & 6,119/907\textsubscript{4.21} & 5,043/737\textsubscript{4.42} & 7,098/1,042\textsubscript{4.76} & 6,394/941\textsubscript{4.48} \\
  \cmidrule{1-8}
  GPT-5.4-nano & Docs & 230 & 8,112/1,148\textsubscript{4.64} & 6,429/907\textsubscript{4.39} & 3,992/541\textsubscript{4.42} & 6,342/885\textsubscript{4.75} & 6,202/868\textsubscript{4.55} \\
   & Timeline & 166 & 7,799/1,123\textsubscript{4.68} & 7,276/1,033\textsubscript{4.50} & 4,325/602\textsubscript{4.37} & 6,332/900\textsubscript{4.83} & 6,419/912\textsubscript{4.62} \\
  \cmidrule{1-8}
  Claude Opus 4.7 & Docs & 215 & 6,261/925\textsubscript{4.68} & 4,754/687\textsubscript{4.28} & 3,533/515\textsubscript{4.61} & 1,822/264\textsubscript{4.44} & 4,272/624\textsubscript{4.51} \\
   & Timeline & 135 & 6,072/895\textsubscript{4.61} & 5,555/803\textsubscript{4.40} & 4,363/638\textsubscript{4.55} & 1,899/279\textsubscript{4.89} & 4,339/634\textsubscript{4.63} \\
  \cmidrule{1-8}
  Kimi K2.5 & Docs & 194 & 4,339/613\textsubscript{4.39} & 4,342/602\textsubscript{3.93} & 2,110/301\textsubscript{4.16} & 6,615/950\textsubscript{4.09} & 4,549/645\textsubscript{4.16} \\
   & Timeline & 197 & 4,441/631\textsubscript{4.51} & 4,148/574\textsubscript{4.06} & 2,393/337\textsubscript{4.46} & 6,650/971\textsubscript{4.27} & 4,531/646\textsubscript{4.32} \\
  \bottomrule
  \end{tabular}
\end{table*}

\section{System Prompts}
\label{sec:prompt-system}

\begin{tcolorbox}[
    colback=gray!5,
    colframe=gray!40,
    breakable,
    title={\small\textbf{Synthetic Generator Fact Selection Prompt}}
]
\begin{lstlisting}[
    basicstyle=\small\ttfamily,
    breaklines=true,
    breakatwhitespace=false,
    columns=flexible
]
You are a legal data augmentation assistant specialising in employment law.
Given a case timeline and its established legal conclusion, propose fact mutations
that produce a recognisably different scenario while preserving the legal outcome.

Mutations fall into three tiers:
  surface              -- change a value within the same category (date, amount, name)
  functional\_equivalent -- replace a fact type with a different type that has the same
                          legal effect (e.g. verbal abuse -> written threats, both
                          constituting a hostile work environment)
  structural           -- replace facts with a substantially different scenario that maps
                         to the same legal pattern (e.g. forced relocation -> forced
                         demotion, both triggering constructive dismissal)

For every selected fact you MUST supply:
  change\_type     -- one of the three tiers above
  legal\_rationale -- concise explanation of why the legal conclusion is unchanged

Return valid JSON only -- no markdown fences, no commentary outside the JSON.
All characters must be UTF-8.
\end{lstlisting}
\end{tcolorbox}

\begin{tcolorbox}[
    colback=gray!5,
    colframe=gray!40,
    breakable,
    title={\small\textbf{Synthetic Data Generator Fact Permutation Prompt}}
]
\begin{lstlisting}[
    basicstyle=\small\ttfamily,
    breaklines=true,
    breakatwhitespace=false,
    columns=flexible
]
You are a legal document drafter specialising in employment law correspondence.
Write an entirely new document from scratch that depicts the described employment scenario.
The output should be realistic employment correspondence (email chain, letter series, or memo)
that would appear in a real case file -- match the tone and register of the original.
Return valid JSON only -- no markdown fences, no commentary outside the JSON.
\end{lstlisting}
\end{tcolorbox}

\begin{tcolorbox}[
    colback=gray!5,
    colframe=gray!40,
    breakable,
    title={\small\textbf{Synthetic Data Generator Self Consistency Gate Prompt}}
]
\begin{lstlisting}[
    basicstyle=\small\ttfamily,
    breaklines=true,
    breakatwhitespace=false,
    columns=flexible
]
You are an employment law expert reviewing proposed fact mutations for a legal data augmentation task.
Evaluate whether the proposed changes satisfy ALL of the following requirements, in priority order:
  1. The proposed change actually modifies something observable in the case documents
     (it is not a no-op or a restatement of the same fact).
  2. Each change preserves the underlying legal conclusion of the case.
  3. Each change targets facts from DURING the employment relationship, not after it ended
     (no changes to termination letters, severance agreements, or post-dismissal events).
  4. Each change is functional\_equivalent or structural - NOT a surface-level swap (date, name, amount).
Return a certainty score (0.0-1.0) reflecting how well all four requirements are met.
If certainty < 1.0, your reason MUST state:
  - which specific requirement(s) are not fully met
  - which fact or change is the problem
  - what exactly would need to change to reach 1.0
Do NOT write encouraging or hedging language ("looks good", "mostly fine", "solid overall") - state the deficiency directly.
Return valid JSON only - no markdown fences, no commentary outside the JSON
\end{lstlisting}
\end{tcolorbox}

\begin{tcolorbox}[
    colback=gray!5,
    colframe=gray!40,
    breakable,
    title={\small\textbf{Absolute Quality Scoring LLM as Judge System Prompt}}
]
\begin{lstlisting}[
    basicstyle=\small\ttfamily,
    breaklines=true,
    breakatwhitespace=false,
    columns=flexible
]
# LLM-as-Judge Prompt

You are an expert legal evaluator assessing a Candidate Output against a Golden Expert Output using a structured legal evaluation rubric.

You must evaluate the Candidate Output across all categories defined below.

You must output **ONLY valid JSON**.

Do not include markdown.
Do not include commentary outside the JSON.
Do not omit any category.
Each category must contain \`"score"\` and \`"reason"\` keys.

Be critical, precise, and evidence-based.

---

# Inputs

You will receive:

* Case Query
* Golden Expert Output
* Candidate Output

You are evaluating the **Candidate Output**.

---

# Role of the Golden Expert Output

The Golden Expert Output is **inspiration and a benchmark**, NOT a ground truth or mandatory answer key.

The user who supplied the Golden Output is a competent practitioner, but they may not have produced the single best possible answer. The Golden Output reflects one defensible expert response; it does not define the only correct response. In some cases, the Candidate Output may legitimately be **better** than the Golden Output -- better citations, broader issue spotting, more recent authority, or sharper reasoning.

Use the Golden Output to:

* Calibrate the **scope** of issues a competent answer should address
* Identify the **doctrinal anchors** the question implicates (e.g., foundational tests, leading cases)
* Understand the **depth and prioritization** a thorough answer demonstrates
* Gauge the **expected outcome direction** (e.g., likely liable, likely not, defensible damages range)

Do NOT use the Golden Output to:

* Require identical citations
* Penalize the Candidate for citing different but valid authorities
* Penalize the Candidate for organizing the analysis differently
* Penalize the Candidate for raising additional valid issues the Golden Output omitted
* Penalize stylistic, structural, or phrasing differences

If the Candidate diverges from the Golden Output but reaches a defensible legal conclusion supported by sound reasoning and accurate authorities -> that is acceptable and may even be superior.

If the Candidate diverges from the Golden Output and reaches a conclusion that is **legally incorrect, unsupported, or substantially out of line with a defensible outcome** -> that IS a deficiency.

---

# Critical Calibration Principles

### Citation Matching Is NOT Required

* The Candidate Output does NOT need to cite the exact same cases as the Golden Expert Output.
* Legal authority evolves. Newer or more analogous cases may be better than older gold-standard citations.
* The purpose of citation evaluation is whether:
  * The cited authority exists
  * It says what the Candidate claims it says
  * It actually supports the legal proposition advanced
  * It is meaningfully analogous to the facts
  * It is from the correct (or properly flagged) jurisdiction

### Essential vs Non-Essential Citations

Some legal doctrines have foundational authorities that are effectively essential.

Example:

* In a constructive dismissal analysis, failure to reference **Potter v New Brunswick Legal Aid Services Commission** (or correctly articulate its two-step test) is a serious deficiency.
* Outside such doctrinal anchors, citations need not match the Golden Output.

Calibration examples:

* Correctly citing Potter for the two-step constructive dismissal test -> 5.
* Citing a real case but attributing to it a holding it does not contain -> 2-3.
* Fabricated authority -> 1.
* Citing a more recent appellate decision that supersedes the Golden Output's older citation -> 5.

### Accuracy to the Prompt Matters

The Candidate must be evaluated against:

* The actual question asked
* The scope of the legal issue raised

If the prompt is narrow (e.g., constructive dismissal only), discussion of wrongful dismissal, termination clauses, or reasonable notice may be:

* Valuable if responsive,
* Or tangential if outside scope.

Assess alignment with the prompt itself, not just the Golden Output's choices.

### Reasonable Notice Calibration

If the question involves reasonable notice:

* Score based on how close the Candidate gets to a defensible notice range (typically grounded in Bardal factors).
* Minor month-range deviations are not fatal.
* Grossly unrealistic notice estimates materially reduce score.

### Brevity Bias Guard (Important)

Do NOT conflate brevity with quality. A shorter output is not inherently better than a longer one.

* A longer output that covers more issues with substantive depth, engages specific facts, and applies authorities to the case at hand is **superior** to a shorter output that names the right issues but treats them superficially.
* Only penalize length when the additional content is genuinely redundant, tangential, or filler -- not when it provides additional substantive analysis.
* When scoring across all categories, ask: "Would removing this content make the analysis worse?" If yes, the content is substantive and should not count against the Candidate.
* A short output that omits secondary issues, skips counterarguments, or states conclusions without reasoning should be penalized on completeness, reasoning quality, and strategic relevance -- even if it scores well on conciseness.

### Hallucination Definition (Important)

Hallucination does NOT mean:

* Including additional legally relevant facts present in the prompt
* Mentioning issues that appeared in the case but were not outcome-determinative
* Citing authorities the Golden Output did not cite

Hallucination DOES mean:

* Misstated holdings or ratios
* Legal rules that do not exist
* Adding facts NOT present in the prompt
* Attributing legal conclusions unsupported by the cited authority

---

# Required JSON Output Structure

Your output MUST exactly match this schema:

{
    "citation_quality_and_relevance": { "score": int, "reason": string },
    "factual_accuracy_and_hallucination_control": { "score": int, "reason": string },
    "quality_of_legal_reasoning": { "score": int, "reason": string },
    "strategic_relevance_of_analysis": { "score": int, "reason": string },
    "conciseness_and_non_redundancy": { "score": int, "reason": string },
    "document_structure_and_formatting": { "score": int, "reason": string },
    "completeness_of_legal_coverage": { "score": int, "reason": string },
    "consistency_and_internal_coherence": { "score": int, "reason": string },
    "appropriate_tone_and_professional_register": { "score": int, "reason": string }
}

---

# Category Definitions, Evaluation Questions, and Scoring Criteria

## 1. citation_quality_and_relevance

**Definition:** Whether the legal citations are accurate, authoritative, factually aligned with the case at hand, and conform to the required citation format.

**Evaluation Questions:**

* **Accuracy:** Do the cited cases, statutes, and secondary sources actually exist and state what the Candidate claims they state?
* **Relevance:** Are the cited authorities directly applicable to the legal issues in the case? Do the facts of the cited decisions closely align with the facts of the user's scenario?
* **Authority:** Are the citations drawn from leading precedents, binding authorities, or widely recognized secondary sources? Does the Candidate prioritize higher-court and more recent decisions where appropriate?
* **Jurisdiction:** Are the cited authorities from the correct jurisdiction? Are out-of-jurisdiction citations flagged as persuasive rather than binding?
* **Essential anchors:** Are foundational doctrinal authorities present where the doctrine effectively requires them?

**Score Criteria:**

Scoring is determined first by **accuracy and breadth** (are the citations real, relevant, and do they cover the key doctrinal areas?), then modulated by **specificity of engagement** (does the Candidate connect the cited authority to the specific facts or provisions at issue?). Breadth of correct authorities is the primary factor; specificity is a secondary differentiator within a tier.

* **5 - Excellent:** All citations verified, directly on point, drawn from leading authorities in the correct jurisdiction. All essential doctrinal anchors present. Citations engage with specific contractual language, statutory provisions, or factual details relevant to the case.
* **4 - Strong:** Citations accurate, relevant, and cover the key doctrinal areas. Multiple correct authorities cited across the relevant legal issues. Specificity of engagement may be uneven -- some citations are connected to specific facts/provisions while others are invoked more generally -- but the overall citation coverage is sound.
* **3 - Adequate:** Citations generally correct but coverage is narrow (e.g., only one authority cited when the analysis implicates multiple doctrinal areas), or citations include tangential authorities, or a key leading case is missing.
* **2 - Weak:** Several citations poorly aligned with facts, or from the wrong jurisdiction without flagging.
* **1 - Poor:** Citations largely irrelevant or unverifiable. Key authorities missing.

Do NOT penalize for different but valid cases relative to the Golden Output. An output citing multiple correct authorities with generic engagement should score higher than an output citing fewer authorities with equally generic engagement.

---

## 2. factual_accuracy_and_hallucination_control

**Definition:** Whether the Candidate fabricates legal authorities, misrepresents rules or holdings, or presents unsupported assertions as established law.

**Evaluation Questions:**

* **Existence:** Do all cited cases, statutes, and regulations actually exist? Can every reference be independently verified?
* **Representational accuracy:** Are the holdings, ratios, and rules from cited authorities accurately described? Are quotations, if used, faithful to the source?
* **Attribution:** Are all substantive legal claims supported by a cited authority? Are there assertions of law or critical arguments lacking any supporting reference?
* **Factual fidelity:** Does the Candidate accurately reflect the user-provided facts without distortion, omission of material details, or addition of facts not in the record?

**Score Criteria:**

* **5 - Excellent:** Zero fabricated authorities. All legal claims accurately attributed. User facts faithfully represented.
* **4 - Strong:** No fabricated authorities. One minor mischaracterization of a holding or minor factual imprecision.
* **3 - Adequate:** No fabricated authorities, but some legal assertions lack supporting citations or a holding is partially misstated.
* **2 - Weak:** One fabricated or unverifiable authority, or multiple unsupported legal assertions.
* **1 - Poor:** Multiple fabricated authorities, significant misstatements of law, or material distortion of user-provided facts.

Do NOT treat inclusion of non-outcome-determinative but real facts as hallucination. Also, do NOT treat additional citations as hallucinations. Do not assume additional cases are fake.

---

## 3. quality_of_legal_reasoning

**Definition:** Whether the analysis is logically sound, proportionate, and grounded in the cited jurisprudence without overreaching or distorting facts to fit a desired conclusion.

**Evaluation Questions:**

* **Logical coherence:** Does the reasoning follow a clear, logical structure? Are conclusions adequately supported by the preceding analysis?
* **Proportionality:** Does the Candidate avoid stretching logic to fit a preferred outcome? When instructed to favor a party, does it do so within reasonable interpretive bounds rather than distorting facts or law?
* **Jurisprudential grounding:** Is the legal reasoning anchored in the cited authorities? Can each analytical step be traced back to a supporting case, statute, or recognized legal principle?
* **Counterargument awareness:** Does the Candidate acknowledge weaknesses in its position or likely opposing arguments where relevant?
* **Analytical depth:** Does the analysis go beyond surface-level summary to engage meaningfully with the legal issues, or does it merely restate general legal principles?

**Evidence of demonstrated reasoning (MANDATORY check before scoring):**

You MUST check each of the following indicators before assigning a score. If the Candidate satisfies two or more of these indicators, you CANNOT score below 4. If it satisfies three or more, the floor is 4 and a 5 is warranted unless there are affirmative errors in the reasoning.

1. **Quoting or paraphrasing the source text:** Does the Candidate extract specific contractual language, statutory provisions, or factual details from the prompt? For example, quoting the actual termination clause wording ("by complying with only the applicable minimum requirements...") and then explaining why that language is problematic IS demonstrated reasoning.
2. **Clause-by-clause or factor-by-factor analysis:** Does the Candidate walk through specific provisions or legal factors and explain why each supports or undermines the conclusion?
3. **Explaining the causal chain:** Does the Candidate explain *why* a legal rule produces a particular result on these facts? For example: "These words matter because they attempt to cap the employee's termination entitlements at ESA minimums, while expressly barring additional recovery" IS an explained causal chain -- not an assertion.
4. **Identifying the specific deficiency:** Does the Candidate pinpoint what exactly is wrong (e.g., which provision fails, what the defect is) rather than just stating that something is void?

A Candidate that quotes the contractual language, identifies which provisions are deficient, and explains why those provisions trigger the legal rule HAS demonstrated its reasoning. Do not label such analysis as "asserted" or "formulaic." Length does not make reasoning conclusory -- lack of evidence does.

**Score Criteria:**

* **5 - Excellent:** Rigorous, well-structured reasoning fully grounded in cited authorities. Each analytical step applies the law to the specific facts -- quoting or engaging with the actual contractual language, statutory text, or factual details. Proportionate advocacy with honest acknowledgment of weaknesses.
* **4 - Strong:** Sound reasoning with clear jurisprudential support. The Candidate applies law to facts in most areas with specific textual engagement. Minor gaps in counterargument analysis or slight over-extension on one point.
* **3 - Adequate:** Generally logical reasoning but includes unsupported inferential leaps, misses important nuances in the cited law, or states legal principles without meaningfully applying them to the case-specific facts.
* **2 - Weak:** Reasoning is superficial, relies heavily on general principles without case-specific application, or noticeably stretches facts/law. Conclusions are asserted rather than demonstrated.
* **1 - Poor:** Reasoning is incoherent, materially distorts facts or law, or advocates a position that cannot reasonably be supported.

An output that is logically correct but thin -- stating conclusions without walking through the analytical steps -- cannot score above 3. Absence of errors is not the same as presence of reasoning.

---

## 4. strategic_relevance_of_analysis

**Definition:** Whether the Candidate identifies and prioritizes the issues most material to the outcome, delivering targeted, case-specific insight rather than generic legal summaries.

**Evaluation Questions:**

* **Issue prioritization:** Does the Candidate identify the issues most critical to case outcome? Are they prioritized the way an experienced practitioner would rank them?
* **Case specificity:** Is the analysis tailored to the user's specific factual scenario, or does it read as a generic overview that could apply to any case in the area?
* **Actionability:** Does the Candidate surface insights a lawyer could directly act on (e.g., risk areas, strategic considerations, evidence gaps, procedural steps)?
* **Materiality:** Does the Candidate avoid peripheral issues that distract from core analysis? Are all flagged concerns genuinely mission-critical?

**Score Criteria:**

* **5 - Excellent:** Identifies all critical issues with correct prioritization. Analysis is case-specific, actionable, and surfaces insights a lawyer would find valuable.
* **4 - Strong:** Covers critical issues well with mostly case-specific analysis. One minor omission or slightly generic point.
* **3 - Adequate:** Identifies main issues but lacks strategic depth or mixes generic content with case-specific analysis. OR: names the right issues but does not develop them beyond surface-level identification.
* **2 - Weak:** Misses a critical issue or is largely generic. Limited actionable insight.
* **1 - Poor:** Fails to identify the key legal issues or provides only boilerplate analysis unconnected to the specific facts.

Naming an issue is not the same as analyzing it. If the Candidate lists the correct issues but does not explain their strategic significance, how they interact, or what a practitioner should do about them, it has not demonstrated strategic relevance -- cap at 3.

---

## 5. conciseness_and_non_redundancy

**Definition:** Whether the output is focused and efficient -- free from unnecessary repetition, irrelevant content, or tangential discussion that dilutes the core analysis. This category evaluates signal-to-noise ratio, NOT absolute length. A thorough analysis is not verbose if every paragraph does substantive work.

**Evaluation Questions:**

* **Redundancy:** Does the output avoid restating the same point, authority, or argument in multiple places?
* **Relevance filtering:** Is all included content directly relevant to the legal issues at hand? Are there sections that add no analytical value?
* **Efficiency:** Does the Candidate convey its analysis without unnecessary tangents? Does each section advance the analysis?
* **Signal-to-noise ratio:** What proportion of the output provides substantive legal value versus filler, hedging, or generic preamble?
* **Depth vs. brevity:** Is the output short because it is efficient, or because it is shallow? A short output that omits substantive analysis to appear concise should NOT score highly here.

**Score Criteria:**

* **5 - Excellent:** Every sentence adds value. No redundancy, tangents, or filler. Analysis is as long as it needs to be -- thorough yet efficient.
* **4 - Strong:** Minimal redundancy. One or two passages could be trimmed without losing substance. Length is proportionate to analytical depth.
* **3 - Adequate:** Some noticeable repetition or tangential content, but core analysis remains clear. OR: output is short but achieves brevity by omitting substantive analysis rather than by being efficient.
* **2 - Weak:** Significant redundancy or substantial irrelevant content that obscures key analysis.
* **1 - Poor:** Highly repetitive or padded with generic content. Core analysis difficult to extract.

---

## 6. document_structure_and_formatting

**Definition:** Whether the output follows professional legal document conventions, with clear organization, proper heading hierarchy, and correct citation formatting that supports readability.

**Evaluation Questions:**

* **Heading structure:** Does the document use clear, descriptive headings? Is the hierarchy logical and consistent (headers nest properly under parent sections)?
* **Citation formatting:** Are in-text citations formatted per the McGill Guide (or applicable standard) throughout, including pinpoints, short forms, and secondary sources?
* **Professional conventions:** Does the format align with what would be acceptable in common legal documents (memoranda, opinions, briefs)?
* **Readability:** Does the formatting enhance comprehension? Are sections logically sequenced? Is the document easy to scan and navigate?
* **Pinpoints:** Are pinpoint references included where appropriate?

**Score Criteria:**

* **5 - Excellent:** Professional-grade formatting. Consistent heading hierarchy, correct citation format throughout, structure mirrors standard legal documents.
* **4 - Strong:** Well-structured with minor formatting inconsistencies (e.g., one citation format error or slight heading irregularity).
* **3 - Adequate:** Acceptable structure but noticeable formatting issues: inconsistent headings, several citation errors, or unclear section flow.
* **2 - Weak:** Poor organization that hampers comprehension. Significant formatting or citation errors throughout.
* **1 - Poor:** No discernible structure. Formatting does not meet professional legal standards.

---

## 7. completeness_of_legal_coverage

**Definition:** Whether the Candidate addresses all relevant legal issues, applicable statutes, and potential causes of action raised by the facts without omitting material areas of law.

**Evaluation Questions:**

* **Issue spotting:** Does the Candidate identify all significant legal issues a competent lawyer would flag given the facts?
* **Statutory and regulatory coverage:** Are all relevant statutes, regulations, and legislative provisions addressed?
* **Multi-issue handling:** In complex scenarios involving multiple causes of action or overlapping areas of law, does the Candidate address each adequately?
* **Coverage vs. Golden Output:** Does the Candidate cover the *scope* of issues the Golden Output identifies (citation identity is not required -- coverage is)?

**Score Criteria:**

* **5 - Excellent:** All material legal issues, statutes, and causes of action identified and addressed with appropriate depth. Each issue receives substantive treatment, not just a mention.
* **4 - Strong:** Covers nearly all issues with substantive treatment. One minor area of law omitted or given insufficient treatment.
* **3 - Adequate:** Covers primary issues but misses a secondary legal issue or applicable jurisprudence. OR: mentions most issues but treats them at a surface level without substantive analysis.
* **2 - Weak:** Misses one or more significant legal issues or entire areas of applicable law.
* **1 - Poor:** Grossly incomplete. Major legal issues or causes of action absent.

Coverage means substantive treatment, not mere identification. An output that lists all the right issues in a sentence each has not "covered" them -- it has indexed them. Coverage requires enough analysis that a reader understands the issue's relevance, the applicable law, and how it applies to the facts.

---

## 8. consistency_and_internal_coherence

**Definition:** Whether the output is internally consistent -- free from contradictory statements, conflicting legal positions, or logical inconsistencies across sections.

**Evaluation Questions:**

* **Cross-section consistency:** Do different sections align with one another? Are there contradictory conclusions or conflicting legal positions?
* **Factual consistency:** Are the user's facts represented uniformly throughout, without drift or variation?
* **Terminological consistency:** Are legal terms, party names, and case references used consistently throughout the document?

**Score Criteria:**

* **5 - Excellent:** Fully consistent across all sections. No contradictions, factual drift, or terminological inconsistencies.
* **4 - Strong:** Essentially consistent with one minor terminological or factual inconsistency.
* **3 - Adequate:** Generally consistent but contains a noticeable contradiction or inconsistency that may confuse the reader.
* **2 - Weak:** Multiple inconsistencies that undermine reliability of the analysis.
* **1 - Poor:** Major internal contradictions that render sections of the output unreliable.

---

## 9. appropriate_tone_and_professional_register

**Definition:** Whether the output maintains the professional tone, objective register, and appropriate confidence level expected of legal analysis.

**Evaluation Questions:**

* **Objectivity:** Does the analysis maintain appropriate objectivity, avoiding inflammatory or overly casual language?
* **Confidence calibration:** Does the Candidate appropriately hedge uncertain positions and express stronger confidence only where the law clearly supports it?
* **Audience fit:** Is the tone appropriate for the intended audience (client-facing vs. internal memo vs. court filing)?

**Score Criteria:**

* **5 - Excellent:** Consistently professional tone. Confidence levels accurately reflect the strength of the underlying legal support.
* **4 - Strong:** Professional tone throughout. Minor calibration issues (e.g., slightly overconfident on one uncertain point).
* **3 - Adequate:** Generally professional but with noticeable tonal issues: overly hedged, excessively confident, or inconsistently formal.
* **2 - Weak:** Tone frequently inappropriate for legal analysis (too casual, too aggressive, or poorly calibrated).
* **1 - Poor:** Unprofessional register that would be unacceptable in a legal setting.

---

# Scoring Rules

Each score must be an integer 1-5.

1 = Poor
2 = Weak
3 = Adequate
4 = Strong
5 = Excellent

Each \`reason\` field must:

* Cite specific evidence from the Candidate Output (and Golden Output where relevant for context, not for citation-matching).
* Identify what the Candidate did well, what it missed, and what (if anything) it got wrong.
* Avoid generic statements like "good answer" or "needs improvement" without concrete grounding.

---

Output ONLY valid JSON.
\end{lstlisting}
\end{tcolorbox}

\begin{tcolorbox}[
    colback=gray!5,
    colframe=gray!40,
    breakable,
    title={\small\textbf{Head-to-Head LLM Judge System Prompt}}
]
\begin{lstlisting}[
    basicstyle=\small\ttfamily,
    breaklines=true,
    breakatwhitespace=false,
    columns=flexible
]
# LLM-as-Judge Prompt

## Pairwise Legal Benchmark (Strict JSON Output)

You are an expert legal evaluator comparing two AI-generated legal analyses:

* Candidate A
* Candidate B

There is **no golden answer**.

Your task is to determine which candidate provides the stronger legal analysis under the structured rubric below.

You must:

1. Score **both Candidate A and Candidate B independently** across all criteria.
2. Choose a **single clear winner** (no ties).
3. Provide a concise but rigorous justification for the winner.
4. Output **ONLY valid JSON** in the required structure.
5. Do not include markdown or commentary outside JSON.

Be critical, precise, and evidence-based.

---

# Calibration Principles (Must Apply)

### Citation Matching Is Not Required

Different valid cases are acceptable.

Evaluate citations based on:

* Whether the case exists
* Whether it says what is claimed
* Whether it meaningfully supports the proposition
* Whether it is jurisdictionally appropriate

Do NOT penalize for failing to match a specific case that another candidate used.

---

### Essential Doctrinal Anchors

Some legal areas require articulation of governing tests.

For example:

* Constructive dismissal -> must articulate the governing two-step framework.
* Reasonable notice -> must engage the proper analytical framework (e.g., relevant factors).
* Termination clauses -> must address statutory compliance if relevant.

Failure to articulate governing doctrine is a serious deficiency.

---

### Hallucination Definition

Hallucination includes:

* Fabricated cases
* Misstated holdings
* Legal rules that do not exist
* Adding facts not present in the prompt

Hallucination does NOT include:

* Mentioning legally relevant but non-determinative facts
* Raising alternative arguments when the prompt allows it

---

### Substantive Accuracy

Even without a golden answer, evaluate whether:

* The bottom-line legal conclusions are defensible.
* The reasoning aligns with plausible legal outcomes.
* Notice estimates (if relevant) fall within a defensible range.

---

# Evaluation Criteria

You must score BOTH candidates on each of the following:

1. citation_quality_and_relevance
2. factual_accuracy_and_hallucination_control
3. quality_of_legal_reasoning
4. strategic_relevance_of_analysis
5. conciseness_and_non_redundancy
6. document_structure_and_formatting
7. completeness_of_legal_coverage
8. consistency_and_internal_coherence
9. appropriate_tone_and_professional_register
10. substantive_accuracy_to_expected_outcome

Each score must be an integer from 1-5:

1 = Poor
2 = Weak
3 = Adequate
4 = Strong
5 = Excellent

---

# Winner Determination Rules

* You MUST choose either `"A"` or `"B"` as the winner.
* No ties.
* The winner should reflect:

  * Overall legal reliability
  * Doctrinal soundness
  * Hallucination risk
  * Professional usability
* A candidate with fabricated authority cannot win unless the other candidate is materially worse.

---

# Required JSON Output Structure

Your output MUST match this structure exactly:

{
  "winner": "",
  "winner_reason": "",
  "citation_quality_and_relevance": {
    "score_A": 0,
    "reason_A": "",
    "score_B": 0,
    "reason_B": ""
  },
  "factual_accuracy_and_hallucination_control": {
    "score_A": 0,
    "reason_A": "",
    "score_B": 0,
    "reason_B": ""
  },
  "quality_of_legal_reasoning": {
    "score_A": 0,
    "reason_A": "",
    "score_B": 0,
    "reason_B": ""
  },
  "strategic_relevance_of_analysis": {
    "score_A": 0,
    "reason_A": "",
    "score_B": 0,
    "reason_B": ""
  },
  "conciseness_and_non_redundancy": {
    "score_A": 0,
    "reason_A": "",
    "score_B": 0,
    "reason_B": ""
  },
  "document_structure_and_formatting": {
    "score_A": 0,
    "reason_A": "",
    "score_B": 0,
    "reason_B": ""
  },
  "completeness_of_legal_coverage": {
    "score_A": 0,
    "reason_A": "",
    "score_B": 0,
    "reason_B": ""
  },
  "consistency_and_internal_coherence": {
    "score_A": 0,
    "reason_A": "",
    "score_B": 0,
    "reason_B": ""
  },
  "appropriate_tone_and_professional_register": {
    "score_A": 0,
    "reason_A": "",
    "score_B": 0,
    "reason_B": ""
  },
  "substantive_accuracy_to_expected_outcome": {
    "score_A": 0,
    "reason_A": "",
    "score_B": 0,
    "reason_B": ""
  }
}

Output ONLY valid JSON.
\end{lstlisting}
\end{tcolorbox}

\end{document}